\documentclass{article}
\usepackage{microtype,graphicx,booktabs,array,hyperref,placeins}
\usepackage[preprint]{icml2027}
\usepackage{amsmath,amssymb,enumitem}
\definecolor{cueblue}{HTML}{245D79}
\definecolor{cuegray}{HTML}{49545C}
\definecolor{tabledivider}{HTML}{C4C7CB}
\newcommand{\paperheading}{On the Transmission of Image Quality Cues in Vision Encoders}
\icmltitlerunning{\paperheading}
\begin{document}
\twocolumn[
\icmltitle{On the Transmission of Image Quality Cues in Vision Encoders}
\icmlsetsymbol{leader}{\ensuremath{\dagger}}
\begin{icmlauthorlist}
\icmlauthor{Jiangcan Jia}{ecnu}
\icmlauthor{Zihan Gu}{iie,ucas,leader}
\icmlauthor{Anran Ding}{kling}
\icmlauthor{Lulu Zhao}{alibaba}
\icmlauthor{Hua Zhang}{iie,ucas}
\icmlauthor{Haichuan Song}{ecnu}
\end{icmlauthorlist}
\icmlaffiliation{ecnu}{East China Normal University}
\icmlaffiliation{iie}{Institute of Information Engineering, Chinese Academy of Sciences}
\icmlaffiliation{ucas}{School of Cyber Security, University of Chinese Academy of Sciences}
\icmlaffiliation{kling}{Kling AI}
\icmlaffiliation{alibaba}{Alibaba Group}
\icmlkeywords{image quality assessment, representation analysis, vision encoders}
\vskip 0.3in
]
\printAffiliationsAndNotice{\textsuperscript{\ensuremath{\dagger}}Project Leader.\quad}
\fancyhead[C]{\small\bfseries\paperheading}
\begin{abstract}
No-reference image quality assessment relies on localized perceptual cues that recognition encoders discard. We study how intermediate quality representations reach a pretrained encoder's output and how quality supervision alters that transmission. Through counterfactual weight transplants between CLIP and its quality-adapted counterpart under a fixed output pipeline, we uncover a transfer reversal: localized updates that improve external quality ranking in the frozen backbone degrade transfer when completing the adapted encoder, whereas source-domain ranking rarely reverses. Probing frozen CLIP reveals linearly accessible intermediate cues that attenuate toward the output; across objectives, fine-tuning realigns late residual writes with this axis while impairing recognition. Because token handoffs show that frozen late blocks convey quality, we introduce \emph{residual protection}, an orthogonal projection holding a compact quality subspace invariant across later updates with frozen weights, raising external ranking across encoder families while largely retaining recognition. In multimodal scorers, anchored \emph{spatial} and convolution-free \emph{token} relays show complementary cross-domain transfer against matched-budget LoRA, with the token relay better retaining visual-interface recognition.
\end{abstract}
\section{Introduction}
\begin{figure*}[t]
\centering
\includegraphics[width=\textwidth]{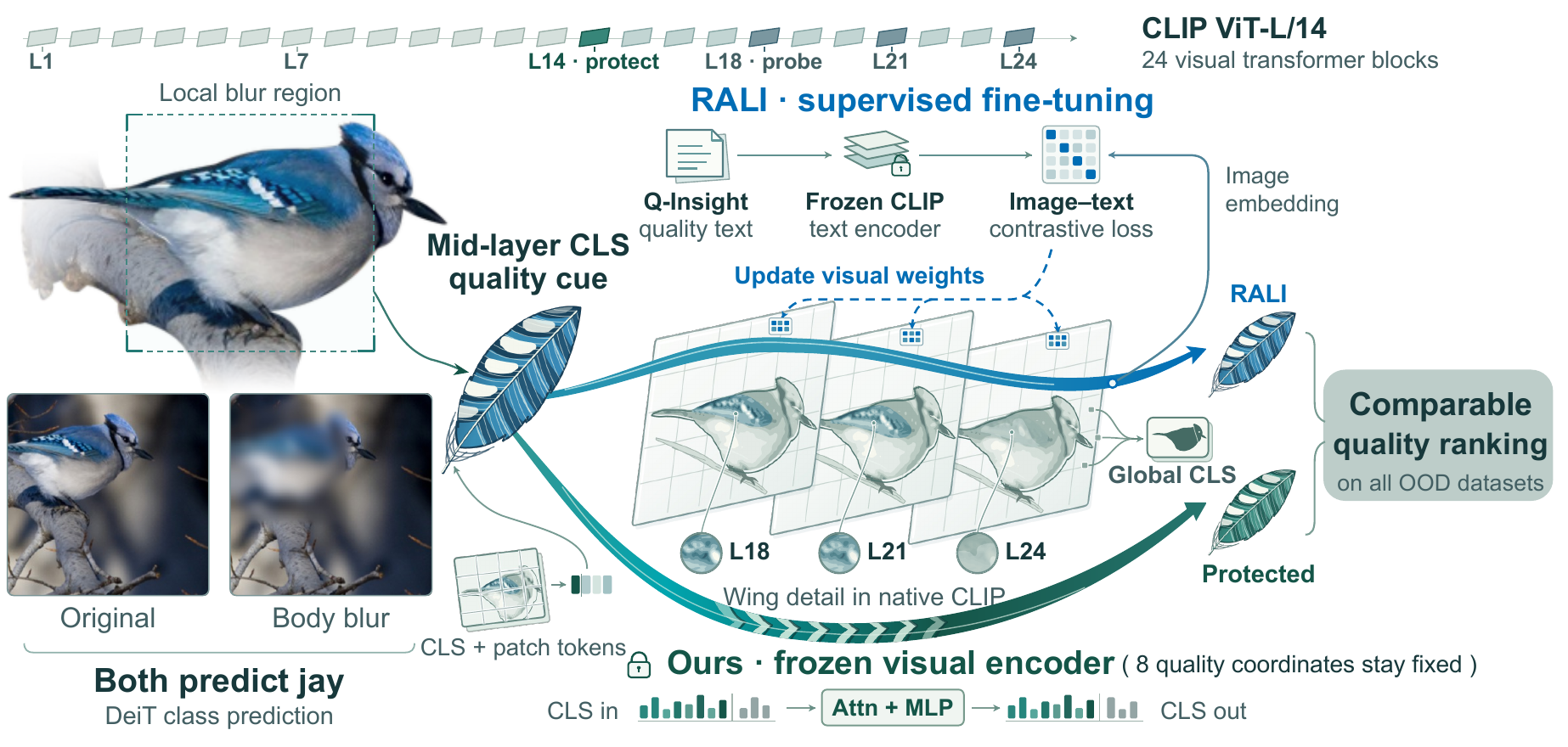}
\caption{\textbf{How do intermediate quality cues reach the output of CLIP?} Left: DeiT \citep{deit} classifies both versions of a CUB-200-2011 blue jay \citep{cub2011} as \emph{jay}. Center: fading feather detail illustrates the declining PIPAL rank correlation when a fixed block-18 linear probe is applied to later class tokens in frozen CLIP ViT-L/14-336. Right: RALI \citep{rali} updates visual weights under quality-text supervision (blue). We freeze all encoder weights and preserve eight class-token coordinates from block~14 onward (green). On each of six external datasets, our KonIQ-fitted readout stays within 0.02 SRCC of RALI's released scorer.}
\label{fig:intro}
\vspace{-5pt}
\end{figure*}

No-reference image quality assessment (IQA) predicts human quality judgments from a single image \citep{koniq}, and modern assessors increasingly build on pretrained vision encoders. Semantic pretraining, however, rewards invariance to localized degradations: in Figure~\ref{fig:intro}, blurring a blue jay's wing effaces its feather texture, yet DeiT classifies both images as \emph{jay}. For perceived quality, spatial context governs severity---softening a background can isolate a subject, whereas blurring foreground plumage diminishes fidelity. Quality prediction thus requires visual distinctions that semantic aggregation discards.

Prevailing IQA methods fine-tune pretrained encoders to regress ratings or align images with quality text \citep{hyperiqa,liqe,rali,deqa}, yet frozen intermediate features already predict quality \citep{park}. This tension poses two questions: \emph{how faithfully do intermediate quality cues reach an encoder's output, and how does supervision alter that transmission?}

We first dissect how localized updates govern transfer between pretrained CLIP \citep{clip} and its quality-adapted counterpart RALI \citep{rali}. Holding RALI's output pipeline fixed, we evaluate all 21 contiguous four-block updates counterfactually: inserting each into frozen CLIP and reverting it from intact RALI. Across six external datasets, every window reverses sign: adding the update to CLIP raises mean Spearman rank correlation (SRCC), and removing it from RALI raises that mean as well. On held-out KonIQ, only one window does so. A local update's marginal transfer effect thus flips sign with the surrounding adapted weights.

Reverting RALI's final six blocks to pretrained CLIP weights exposes this tension: external SRCC rises even though these frozen blocks process an adapted prefix. Probing that boundary before fine-tuning shows the signal is already present. A KonIQ-fitted linear ridge readout on the block-18 class token (CLS) of frozen CLIP ViT-L/14-336 reaches 0.754 mean external SRCC, within 0.001 of RALI's released scorer (0.755), whereas an identical readout at CLIP's final embedding drops to 0.702. Linearly accessible quality cues reside six blocks before the output, yet attenuate across CLIP's final layers.

Holding the block-18 direction fixed across blocks 18--24 traces this attenuation. On PIPAL, its SRCC drops from 0.555 to 0.358 in frozen CLIP while staying nearly stationary in intact RALI (0.480 to 0.475). On held-out KonIQ, regressing summed post-block-18 residual updates along this axis on the original block-18 score yields a steeper slope than frozen CLIP under scalar, short-prompt, and description-based (RALI) supervision, showing tighter late-write alignment with this axis.

How little adapted state do frozen late blocks need? On a screening subset, transplanting solely RALI's block-17 CLS token into frozen CLIP under the fixed RALI output pipeline surpasses intact RALI in external SRCC. This sharpens our question: \emph{can a frozen encoder carry its intermediate quality coordinates to the output while preserving recognition?}

Bypassing late blocks destroys semantic alignment: routing the block-18 CLS token straight to CLIP's output head collapses CIFAR-100 zero-shot accuracy from 77.24\% to 2.18\%. Figure~\ref{fig:intro} contrasts visual fine-tuning in RALI (blue) with \emph{residual protection} (green). At each downstream block, we project the net residual update orthogonal to a KonIQ-fitted eight-dimensional quality subspace, fixing those coordinates while the complementary representation evolves, and apply a calibrated gain before the native head. Across four frozen configurations spanning CLIP, DINOv2 \citep{dino}, and SigLIP \citep{siglip}, this raises mean external SRCC; on CLIP-336, KonIQ-selected block-14 protection reaches 0.744 external SRCC and 75.85\% zero-shot accuracy.

Multimodal scorers read visual token sequences via a patch merger. Extending interface-preserving transmission to Qwen2.5-VL \citep{qwen} trained solely on KonIQ, we compare two anchored relays against matched-budget LoRA. At epoch three, a \emph{spatial relay} improves external SRCC over LoRA, driven largely by CSIQ, whereas a convolution-free \emph{token relay} yields a similar mean while improving PIPAL correlation and retaining higher linear-probe recognition at both visual interfaces.

\noindent\emph{Contributions.}
\begin{itemize}[nosep,leftmargin=*]
    \item We uncover a sign reversal in the marginal external transfer effects of contiguous CLIP-to-RALI updates under a fixed output pipeline, pairing token handoffs with fixed-direction tracing to characterize quality transmission.
    \item We formulate \emph{residual protection}, an orthogonal projection with calibrated gain that keeps all encoder weights frozen while raising external SRCC across four configurations spanning CLIP, DINOv2, and SigLIP.
    \item We evaluate anchored \emph{token} and \emph{spatial} relays against matched-budget LoRA on KonIQ-trained Qwen2.5-VL, quantifying quality transfer and linear-probe recognition at both visual interfaces.
\end{itemize}

\section{Related Work}
No-reference IQA predicts perceptual quality using CNNs, transformers, multi-scale fusion, and self-supervised distortion features \citep{nima,dbcnn,hyperiqa,musiq,maniqa,topiq,arniqa}. Vision--language assessors adapt CLIP via paired prompts \citep{clipiqa}, crop--text matching \citep{liqe}, multi-layer probes \citep{park}, or reasoning-aligned encoders \citep{rali}, while MLLMs learn scoring or comparison via supervised tuning \citep{qalign,compare2score,deqa} and quality reasoning via reinforcement learning \citep{vqr1,qinsight,zoomiqa,iqat1}. Whereas these works optimize backbones or read separate layers for quality, we study how late residual dynamics govern transmission to the native output and how selective protection or anchored relays preserve recognition.

Interpretability studies of vision encoders examine how features evolve across depth, neurons, and residual components. Layer-wise analyses show that ViTs retain fine spatial cues through skip connections while deep units specialize in semantics \citep{raghu2021vit,ghiasi2022visual}. In CLIP, neurons encode multimodal concepts \citep{goh2021multimodal}, and human-readable attributes form sparse linear directions \citep{bhalla2024splice}. Residual decompositions further attribute CLIP's output to direct layer, head, and patch writes \citep{gandelsman2024decomposition} and trace how late attention mediates intermediate MLP neurons \citep{gandelsman2025secondorder}. Building on these tools, we apply fixed-direction residual tracing and counterfactual block interventions to perceptual quality cues across frozen and adapted models.

\section{Transfer Reversal in Quality Adaptation}\label{sec:mechanism}
Quality fine-tuning updates weights throughout the visual encoder \citep{hyperiqa,liqe,rali}. We measure transfer by averaging Spearman rank correlations (SRCC) with human ratings across six external datasets (SPAQ, LIVE Challenge, KADID, CSIQ, PIPAL and AGIQA). For every window of four consecutive blocks, adding its update to CLIP and removing it from RALI both improve mean external SRCC.

\subsection{Marginal effects of four-block updates}\label{sec:reversal}
We fix RALI's terminal layer normalization, visual projection, PCA transform and prototype scorer \citep{rali}. Let $B$ denote the pretrained CLIP ViT-L/14-336 backbone \citep{clip} with these output components and $R$ the full RALI model. Each of the 21 contiguous four-block windows defines an update $W$ equal to the difference between its RALI and CLIP weights.

\begin{figure}[htbp]
\vspace{-6pt}
\centering
\includegraphics[width=\columnwidth]{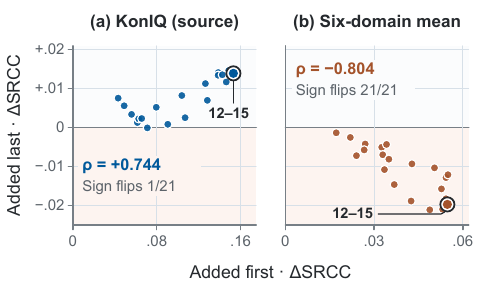}
\par\vspace{-4pt}
\caption{Four-block updates added first or last with the RALI head fixed. Rings mark blocks 12--15.}
\label{fig:reversal}
\vspace{-14pt}
\end{figure}

We measure the marginal effect of $W$ on a metric $Q$ in two contexts (Figure~\ref{fig:reversal}). Adding $W$ first changes only the selected window in $B$. Adding it last completes $R$ from $R-W$, where the selected window alone retains its CLIP weights. The two effects are
\begin{align}
\Delta_{\mathrm{first}}(W) &= Q(B + W) - Q(B),\nonumber\\
\Delta_{\mathrm{last}}(W)  &= Q(R) - Q(R - W),
\label{eq:marginal}
\end{align}
Reverting $W$ improves $Q$ when $\Delta_{\mathrm{last}}(W)<0$.

All 21 updates raise mean external SRCC when added first and lower it when added last. Larger initial gains tend to predict larger losses in the adapted model. Only one update changes sign on held-out KonIQ. The count on individual external datasets ranges from two on SPAQ to 21 on AGIQA. The Spearman correlation between the two window rankings is $-0.804$ for mean external SRCC and $+0.744$ for KonIQ. With raw PLCC, all 21 updates change sign on the external mean ($\rho=-0.830$) and none on KonIQ ($\rho=+0.778$).

For blocks 12--15, adding the update first raises mean external SRCC from 0.6962 to 0.7509. Adding it last lowers the mean from 0.7746 to 0.7549 and raises KonIQ SRCC from 0.9034 to 0.9174.

\subsection{Update strength and spectral truncation}\label{sec:overshoot}
\begin{figure}[htbp]
\vspace{-4pt}
\centering
\includegraphics[width=\columnwidth]{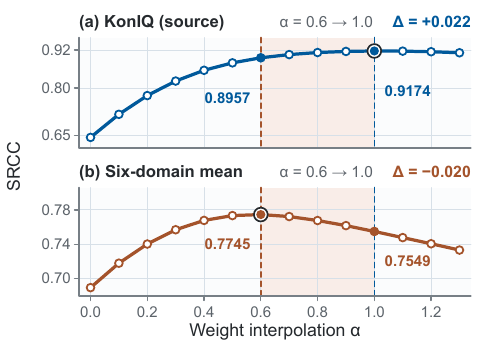}
\par\vspace{-5pt}
\caption{Weight interpolation $\theta(\alpha)=(1-\alpha)\theta_{\rm CLIP}+\alpha\theta_{\rm RALI}$ with the RALI scorer fixed. Shading spans the external and KonIQ SRCC peaks.}
\label{fig:overshoot}
\vspace{-6pt}
\end{figure}

We scale the entire visual update from CLIP to RALI by $\alpha$, including the terminal normalization and projection. We sweep $\alpha$ from 0 to 1.3 in steps of 0.1 (Figure~\ref{fig:overshoot}). RALI's PCA transform and prototype scorer stay fixed. Mean external SRCC peaks at $\alpha=0.6$ and falls from 0.7745 to 0.7549 as $\alpha$ reaches 1.0. Over the same interval, KonIQ SRCC rises from 0.8957 to its peak of 0.9174. Both $\alpha=0.8$ and $\alpha=0.9$ outperform full adaptation in SRCC and raw PLCC on every external dataset.

We next vary the rank of each weight update (Table~\ref{tab:spectral}). We train two models from the same CLIP-336 initialization on 7,046 KonIQ images, one with scalar regression and one with short prompts. For all three models, we compute the singular value decomposition of each visual weight update matrix. We retain all components (\mbox{Full-2D}), the leading eight (\mbox{Head-8}), or the remainder (\mbox{Tail-8+}). Each reconstruction uses CLIP's pretrained biases and normalization parameters and a separately fitted KonIQ ridge readout.

\begin{table}[htb]
\centering\footnotesize\setlength{\tabcolsep}{2.2pt}\renewcommand{\arraystretch}{1.04}
\caption{Spectral truncation of CLIP-336 updates with pretrained biases and norms and a refitted KonIQ ridge~readout. $\Delta_{\rm ext}$ is the six-domain SRCC change from Full-2D (paired 95\% bootstrap CI). ZS is CIFAR-100 zero-shot accuracy (\%).}
\label{tab:spectral}
\vspace{-2pt}
\begin{tabular*}{\columnwidth}{@{\extracolsep{\fill}}l!{\color{tabledivider}\vrule width 0.35pt}rrl!{\color{tabledivider}\vrule width 0.35pt}r@{}}\toprule
Variant & KonIQ & Ext. & $\Delta_{\mathrm{ext}}$ {\scriptsize (95\% CI)} & ZS\\\midrule
\multicolumn{5}{@{}l}{\textit{Scalar fine-tuning}}\\
Full-2D & 0.952 & 0.757 & --- & 33.1\\
Head-8 & 0.947 & \textbf{0.770} & $+.013$ {\scriptsize $[.012,.015]$} & 45.1\\
Tail-8+ & 0.895 & 0.737 & $-.020$ {\scriptsize $[-.026,-.014]$} & 75.2\\
\midrule[.3pt]
\multicolumn{5}{@{}l}{\textit{Short-prompt fine-tuning}}\\
Full-2D & 0.950 & 0.753 & --- & 43.1\\
Head-8 & 0.945 & \textbf{0.760} & $+.007$ {\scriptsize $[.005,.009]$} & 51.0\\
Tail-8+ & 0.906 & 0.730 & $-.022$ {\scriptsize $[-.027,-.017]$} & 76.4\\
\midrule[.3pt]
\multicolumn{5}{@{}l}{\textit{RALI-CLIP}}\\
Full-2D & 0.923 & 0.741 & --- & 43.9\\
Head-8 & 0.922 & \textbf{0.750} & $+.010$ {\scriptsize $[.008,.012]$} & 54.0\\
Tail-8+ & 0.898 & 0.740 & $-.000$ {\scriptsize $[-.006,+.005]$} & 75.6\\
\bottomrule\end{tabular*}

\par\vspace{-4pt}
\end{table}

Head-8 improves mean external SRCC over Full-2D by 0.0135 for scalar tuning, 0.0071 for short-prompt tuning and 0.0098 for RALI. All three paired 95\% bootstrap intervals lie above zero. Head-8 also improves CIFAR-100 zero-shot accuracy by 7.8--12.0 percentage points.

{\clubpenalty=10000
Under scalar tuning, a rank-one reconstruction yields 0.7639 external SRCC and 66.99\% zero-shot accuracy. For RALI, the refitted readouts yield 0.7504 external SRCC for \mbox{Head-8}, 0.7407 for Full-2D and 0.7403 for Tail-8+. The paired difference between Tail-8+ and Full-2D is $-0.0004$ (95\% CI $[-0.0064,0.0049]$).\par}

\subsection{Transferring a single token to frozen CLIP}\label{sec:handoff}
With the RALI head fixed, restoring CLIP weights in blocks 19--24 raises mean external SRCC from 0.7549 to 0.7663 (Appendix~\ref{app:handoffs}). We next vary the handoff depth and the tokens passed to CLIP.

\begin{figure}[htbp]
\vspace{-6pt}
\centering
\includegraphics[width=\columnwidth]{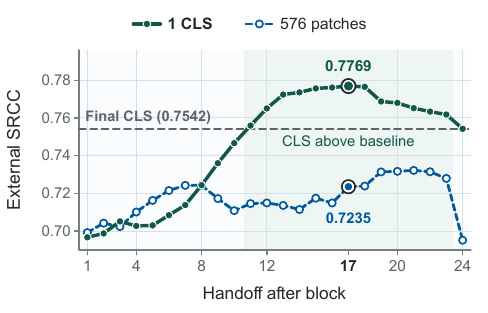}
\par\vspace{-4pt}
\caption{Single-block transfer from RALI to frozen CLIP with a fixed RALI head. The dashed line marks RALI's final CLS on the same subset ($\leq 600$ images per external dataset).}
\label{fig:handoff}
\vspace{-7pt}
\end{figure}

We run both encoders on up to 600 images per external dataset (Figure~\ref{fig:handoff}). At one block boundary per run, we transfer RALI's class token (CLS) or all 576 patch tokens into CLIP. Frozen CLIP processes the resulting sequence through the remaining blocks.

{\clubpenalty=10000
CLS transfer peaks at block~17 with a mean external SRCC of 0.7769. Transferring all 576 patches yields 0.7235 at the same block and peaks at 0.7322 at block~21. At every block from 11 through 23, CLS transfer exceeds both scores of RALI's final CLS on this subset (0.7542 SRCC and 0.7769 raw PLCC).\par}

\section{Interface-Preserving Quality Transmission}\label{sec:method}
In Section~\ref{sec:handoff}, frozen CLIP processes a token supplied by RALI. We now draw the quality signal from the same encoder that delivers it to the scorer. For global image embeddings, we preserve selected coordinates through the remaining blocks. For spatial token sequences, we relay intermediate features to the multimodal scoring interface.

\subsection{Subspace protection in frozen encoders}\label{sec:protect}
In frozen CLIP-336, ridge predictors fitted on KonIQ \citep{koniq} reach 0.7539 mean external SRCC at the block-18 CLS token and 0.7024 at the final embedding (Appendix~\ref{app:full}). Sending that intermediate token directly to the output head reduces CIFAR-100 zero-shot accuracy from 77.24\% to 2.18\%. Scaling all subsequent CLS updates by 0.25 yields 61.99\% accuracy (Appendix~\ref{app:sweeps}). We preserve eight quality coordinates while running every block.

For each frozen encoder, we select the reference block that minimizes mean squared error in five-fold cross-validation on the KonIQ training set. This selects block~14 for CLIP-336. At the selected block, we normalize the ridge weight vector to obtain $u$. We rank the leading 512 principal components of the training features by the absolute correlation of their scores with human ratings. QR factorization of $u$ and the seven highest-ranked directions gives an orthonormal basis $U\in\mathbb{R}^{d\times r}$ for the protected activation subspace ($r=8$).

\begin{figure}[htbp]
\vspace{-2pt}
\centering
\includegraphics[width=\columnwidth]{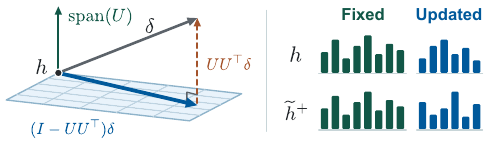}
\par\vspace{-4pt}
\caption{Projecting out $UU^\top\delta$ keeps eight quality coordinates fixed at each residual step.}
\label{fig:method-protect}
\vspace{-5pt}
\end{figure}

{\clubpenalties 4 10000 10000 10000 0
For a token $h\in\mathbb{R}^d$ entering a subsequent block, let $\delta$ denote its net residual update. We remove the component of $\delta$ in the protected subspace (Figure~\ref{fig:method-protect}):
\begin{equation}
\widetilde h^+=h+(I-UU^\top)\delta,\qquad
U^\top\widetilde h^+=U^\top h.
\label{eq:protect}
\end{equation}\par}

We apply this $O(dr)$ projection to the CLS token in CLIP and DINOv2 \citep{clip,dino} and to every patch in SigLIP \citep{siglip}. Immediately before the native head, we rescale the protected coordinates once, mapping each protected token $h$ to $h+(g_*-1)UU^\top h$. We calibrate the gain on unlabeled held-out KonIQ images. It depends on the ratio $\kappa$ of mean final to reference feature norms and the head's sensitivity $\eta$ along $u$ (Appendix~\ref{app:encoder-details}):
\begin{equation}
g_* = \min\!\left\{6,\;\max\!\left\{1,\;\frac{\kappa}{\max(\eta, 0.25)}\right\}\right\}.
\label{eq:gain}
\end{equation}
We fit the final ridge readout on the encoder outputs and KonIQ training ratings.

\subsection{Token and spatial relays at the patch merger}\label{sec:relay}
Qwen2.5-VL \citep{qwen} merges each $2\times2$ group of patches into one decoder token. Between blocks 18 and 32, the mean feature norm grows $18.6\times$ in the frozen vision tower. We test whether intermediate quality cues can improve scoring when supplied directly to the merger output. On the 6,369-image screening set, injecting global and local block-18 KonIQ ridge scores raises KonIQ SRCC from 0.6385 to 0.8444 and external SRCC from 0.6535 to 0.6921 (Appendix~\ref{app:multi}).

\begin{figure}[!t]
\vspace{-2pt}
\centering
\includegraphics[width=0.94\columnwidth]{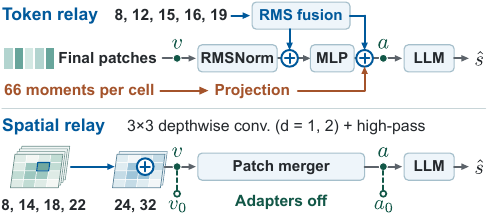}
\par\vspace{-5pt}
\caption{Blue arrows show where each relay adds features. Both use training-only anchors (dashed) on the final patch mean $v$ and merger output mean $a$.}
\label{fig:method-relay}
\vspace{-14pt}
\end{figure}

We compare two learned relays (Figure~\ref{fig:method-relay}). Both freeze the backbone, use rank-32 decoder LoRA (80.74M weights) and FP32 master weights, and initialize the relay exits to zero to match the base model at step zero.

\emph{Token relay} uses no convolutions: (i) stage-graded FP32 LoRA across all 32 vision blocks (attention and MLP) and the merger, concentrating rank in blocks 9--24 (ranks 4/8/6 across blocks 1--8, 9--24, 25--32 at 6M; 12/20/16 at 15M); (ii) a dual-exit relay fusing RMS-normalized tokens from blocks $\{8,12,15,16,19\}$ into both post-RMSNorm merger inputs (bypassing late norm dilution) and merger outputs; and (iii) a pre-normalization readout of 66 moments per merged cell---$14\times14$ RGB means/stds, $28\times28$ opponent chrominance ($R{-}G$, $\tfrac{1}{2}(R{+}G){-}B$) moments, global RGB/opponent moments, and pre-RMSNorm DC ratios and log-RMS scales from blocks $\{0,16,32\}$---projected to the merger output.

\emph{Spatial relay} keeps the frozen backbone and interface anchoring while adding rasterized cross-patch convolutions to combine information from neighboring $14\times14$ patches. We map tokens bijectively from window order to raster order to recover spatial neighbors. At each vision block, we apply depthwise convolutions ($d\in\{1,2\}$) with a high-pass branch on the $32\times32$ grid. The relay connects blocks $\{8,14,18,22\}$ to full-attention blocks $\{24,32\}$ and pairs an RGB stem and $28\times28$ high-frequency bypass with attention LoRA ($r=16$), merger LoRA ($r=32$), and a merger adapter (14.79M visual+merger weights; Appendix~\ref{app:budgets}).

{\clubpenalties 6 10000 10000 10000 10000 10000 0
\setlength{\abovedisplayskip}{4pt}\setlength{\belowdisplayskip}{4pt}%
Both relays omit prefix cross-entropy and optimize DeQA pairwise fidelity loss $\mathcal L_{\rm pair}$ \citep{deqa} plus five-level KL divergence while anchoring $v$ and $a$ to $v_0$ and $a_0$ (adapters off). With $d(z,z_0)=1-\cos(z,z_0)$, token relay uses a trust-region cone ($\tau=0.960$) at the merger,
\begin{align}
\mathcal L_{\rm tok}={}&\mathcal L_{\rm pair}+0.12\,D_{\rm KL}(p\Vert\widehat p)\nonumber\\
 &+0.08\,d(v,v_0)+0.003\,d(a,a_0)\nonumber\\
 &+0.06\max(0,\,\tau-\cos(a,a_0)),
\label{eq:anchor}
\end{align}
whereas spatial relay uses $0.12\,d(v,v_0)+0.03\,d(a,a_0)$. At inference, both return \mbox{$\hat s = \sum_{k=1}^{5} k\,\hat p_k$}.\par}

\section{Experiments}\label{sec:apps}

\begin{table*}[!t]
\centering\small\setlength{\tabcolsep}{1.2pt}\renewcommand{\arraystretch}{0.95}
\caption{KonIQ-trained assessors (PLCC/SRCC). Tuned counts updated neural parameters. Bold and underline mark the best and second-best values among baselines and block 14. The exploratory block-18 row is excluded from ranking because its gain was chosen by the seven-dataset evaluation mean.}
\label{tab:koniq-bench}
\vspace{-3pt}
\resizebox{\linewidth}{!}{\begin{tabular}{@{}lr!{\color{tabledivider}\vrule width 0.35pt}*{7}{c}!{\color{tabledivider}\vrule width 0.35pt}c@{}}\toprule
Method & Tuned & KonIQ & SPAQ & KADID & PIPAL & LIVE-W & AGIQA & CSIQ & Mean\\
\midrule
NIMA {\scriptsize\citep{nima}} & 3.22--134.3M & .896\textcolor{cuegray}{/}.859 & .838\textcolor{cuegray}{/}.856 & .532\textcolor{cuegray}{/}.535 & .390\textcolor{cuegray}{/}.399 & .814\textcolor{cuegray}{/}.771 & .715\textcolor{cuegray}{/}.654 & .695\textcolor{cuegray}{/}.649 & .697\textcolor{cuegray}{/}.675\\
DBCNN {\scriptsize\citep{dbcnn}} & 15.31M & .884\textcolor{cuegray}{/}.875 & .812\textcolor{cuegray}{/}.806 & .497\textcolor{cuegray}{/}.484 & .384\textcolor{cuegray}{/}.381 & .773\textcolor{cuegray}{/}.755 & .730\textcolor{cuegray}{/}.641 & .586\textcolor{cuegray}{/}.572 & .667\textcolor{cuegray}{/}.645\\
HyperIQA {\scriptsize\citep{hyperiqa}} & 27.38M & .917\textcolor{cuegray}{/}.906 & .791\textcolor{cuegray}{/}.788 & .506\textcolor{cuegray}{/}.468 & .410\textcolor{cuegray}{/}.403 & .772\textcolor{cuegray}{/}.749 & .702\textcolor{cuegray}{/}.640 & .752\textcolor{cuegray}{/}.717 & .693\textcolor{cuegray}{/}.667\\
MUSIQ {\scriptsize\citep{musiq}} & 27M & .924\textcolor{cuegray}{/}\textbf{.929} & .868\textcolor{cuegray}{/}.863 & .575\textcolor{cuegray}{/}.556 & .431\textcolor{cuegray}{/}.431 & .789\textcolor{cuegray}{/}.830 & .722\textcolor{cuegray}{/}.630 & .771\textcolor{cuegray}{/}.710 & .726\textcolor{cuegray}{/}.707\\
MANIQA {\scriptsize\citep{maniqa}} & 114.16M & .849\textcolor{cuegray}{/}.834 & .768\textcolor{cuegray}{/}.758 & .499\textcolor{cuegray}{/}.465 & .457\textcolor{cuegray}{/}.452 & .849\textcolor{cuegray}{/}.832 & .723\textcolor{cuegray}{/}.636 & .623\textcolor{cuegray}{/}.627 & .681\textcolor{cuegray}{/}.658\\
CLIP-IQA+ {\scriptsize\citep{clipiqa}} & 8,192 & .909\textcolor{cuegray}{/}.895 & .866\textcolor{cuegray}{/}.864 & .653\textcolor{cuegray}{/}.654 & .427\textcolor{cuegray}{/}.419 & .832\textcolor{cuegray}{/}.805 & .736\textcolor{cuegray}{/}.685 & .772\textcolor{cuegray}{/}.719 & .742\textcolor{cuegray}{/}.720\\
LIQE {\scriptsize\citep{liqe}} & 151.28M & .901\textcolor{cuegray}{/}.895 & .860\textcolor{cuegray}{/}.862 & \underline{.720}\textcolor{cuegray}{/}\textbf{.735} & .480\textcolor{cuegray}{/}.501 & .842\textcolor{cuegray}{/}\underline{.865} & .739\textcolor{cuegray}{/}.697 & .782\textcolor{cuegray}{/}\textbf{.808} & .761\textcolor{cuegray}{/}.766\\
RALI {\scriptsize\citep{rali}} & 304.42M & \underline{.939}\textcolor{cuegray}{/}.922 & \textbf{.897}\textcolor{cuegray}{/}\textbf{.897} & \textbf{.723}\textcolor{cuegray}{/}\underline{.725} & \underline{.527}\textcolor{cuegray}{/}\textbf{.528} & \textbf{.896}\textcolor{cuegray}{/}\textbf{.876} & \underline{.779}\textcolor{cuegray}{/}\underline{.715} & \textbf{.828}\textcolor{cuegray}{/}\underline{.788} & \underline{.798}\textcolor{cuegray}{/}\textbf{.779}\\
\midrule[.3pt]
\multicolumn{10}{@{}l}{\itshape Rank-eight protection on frozen CLIP ViT-L/14-336 \citep{clip}}\\
Block 14, $g=6$ {\scriptsize (Ours)} & 0 & \textbf{.940}\textcolor{cuegray}{/}\underline{.924} & \underline{.895}\textcolor{cuegray}{/}\underline{.893} & .718\textcolor{cuegray}{/}.710 & \textbf{.530}\textcolor{cuegray}{/}\underline{.515} & \underline{.891}\textcolor{cuegray}{/}.857 & \textbf{.824}\textcolor{cuegray}{/}\textbf{.716} & \underline{.809}\textcolor{cuegray}{/}.775 & \textbf{.801}\textcolor{cuegray}{/}\underline{.770}\\
Block 18, $g=4$ {\scriptsize (Ours)} & 0 & .934\textcolor{cuegray}{/}.917 & .895\textcolor{cuegray}{/}.892 & .765\textcolor{cuegray}{/}.757 & .585\textcolor{cuegray}{/}.559 & .880\textcolor{cuegray}{/}.852 & .791\textcolor{cuegray}{/}.694 & .839\textcolor{cuegray}{/}.805 & .813\textcolor{cuegray}{/}.782\\
\bottomrule\end{tabular}}

\par\vspace{-1pt}
\end{table*}

\begin{table*}[!t]
\centering\small\setlength{\tabcolsep}{1.2pt}\renewcommand{\arraystretch}{0.95}
\caption{Rank-eight protection in frozen encoders. $\Delta$ is the gain over native external SRCC with a paired 95\% bootstrap interval.}
\label{tab:frozen-transfer}
\vspace{-3pt}
\resizebox{\linewidth}{!}{\begin{tabular}{@{}lr!{\color{tabledivider}\vrule width 0.35pt}cc!{\color{tabledivider}\vrule width 0.35pt}cccr@{}}\toprule
 &  & \multicolumn{2}{c}{Seven datasets, PLCC/SRCC} & \multicolumn{4}{c}{Six external datasets, SRCC}\\
\cmidrule(lr){3-4}\cmidrule(lr){5-8}
Encoder & $g_*$ & Native & Protected {\scriptsize (Ours)} & Intermediate & Native & Protected {\scriptsize (Ours)} & $\Delta$ [95\% CI]\\
\midrule
CLIP-L/14, 224 {\scriptsize\citep{clip}} & 6.00 & .763\textcolor{cuegray}{/}.732 & .790\textcolor{cuegray}{/}.762 & 0.706 & 0.714 & 0.737 & +0.023 [0.016, 0.030]\\
CLIP-L/14, 336 {\scriptsize\citep{clip}} & 6.00 & .758\textcolor{cuegray}{/}.725 & .801\textcolor{cuegray}{/}.770 & 0.721 & 0.703 & 0.744 & +0.041 [0.033, 0.048]\\
DINOv2-L {\scriptsize\citep{dino}} & 6.00 & .607\textcolor{cuegray}{/}.552 & .738\textcolor{cuegray}{/}.689 & 0.687 & 0.521 & 0.658 & +0.136 [0.124, 0.149]\\
SigLIP-SO400M {\scriptsize\citep{siglip}} & 4.47 & .773\textcolor{cuegray}{/}.744 & .785\textcolor{cuegray}{/}.756 & 0.714 & 0.721 & 0.734 & +0.013 [0.010, 0.015]\\
\bottomrule\end{tabular}}

\par\vspace{-4pt}
\end{table*}

\subsection{Experimental setup and metrics}\label{sec:expsetup}
We fit ridge predictors on KonIQ training images \citep{koniq}, calibrate the output gain of each frozen encoder using unlabeled images from the KonIQ test split that also enter the source evaluation, and train all matched Qwen2.5-VL-7B adaptations \citep{qwen} on the same 7,046 KonIQ images. Across every backbone, we evaluate transfer to the same six external datasets covering natural photographs (SPAQ and LIVE Challenge), synthetic distortions (KADID and CSIQ), restored images (PIPAL) and generated images (AGIQA).

We compute SRCC on the original scores and PLCC after fitting a logistic map on each evaluation split. We average correlations equally across all seven datasets or across the external datasets alone. Paired 95\% bootstrap intervals use the same resampled images for both models within each dataset. We measure object recognition with CLIP's zero-shot classifier, refitted linear probes and Qwen's four-choice answers (Appendix~\ref{app:impl}).

\subsection{Quality scoring with frozen vision encoders}\label{sec:encoders}

\subsubsection{Subspace protection on CLIP}\label{sec:clip-bench}
In Section~\ref{sec:handoff}, transferring a single CLS token from RALI at block~17 lets frozen CLIP outperform the full RALI model on the screening set. We test how much quality information CLIP can deliver through its own CLS token. We fit the subspace and the final ridge predictor on 7,046 KonIQ training images. Five-fold validation selects block~14 of CLIP ViT-L/14-336. Equation~\ref{eq:protect} preserves eight CLS coordinates through the remaining ten blocks, and Equation~\ref{eq:gain} gives $g_*=6$.

Protection raises seven-dataset mean SRCC from 0.725 to 0.770 and PLCC from 0.758 to 0.801 with all encoder weights frozen (Tables~\ref{tab:koniq-bench} and~\ref{tab:frozen-transfer}). The published RALI scorer reaches 0.779 SRCC and 0.798 PLCC with 304.42M tuned parameters. The gap in seven-dataset mean SRCC is 0.009. On the six external datasets alone, the block-14 readout reaches 0.744 SRCC, compared with 0.755 for RALI.

In an exploratory sweep at block~18, rank-eight protection with $g=4$ achieves the highest seven-dataset mean SRCC in the sweep (0.782, with 0.813 PLCC). This choice uses the evaluation scores of all seven datasets (Appendix~\ref{app:sweeps}). The source-selected block-14 configuration scores higher on KonIQ (0.924 vs.\ 0.917) and AGIQA (0.716 vs.\ 0.694). The block-18 configuration scores higher on KADID (0.757 vs.\ 0.710), CSIQ (0.805 vs.\ 0.775) and PIPAL (0.559 vs.\ 0.515). The two configurations differ in reference depth, fitted subspace and output gain, so these comparisons cannot isolate the effect of depth.

\subsubsection{Transfer across vision encoders}\label{sec:cross-encoders}
\begin{table*}[!t]
\centering\small\setlength{\tabcolsep}{1.1pt}\renewcommand{\arraystretch}{0.87}
\caption{KonIQ-trained MLLMs (PLCC/SRCC). Tuned lists updated weights (full for published; visual+merger for matched Qwen2.5-VL-7B sharing 80.74M decoder LoRA). Bold and underline rank the top two distinct values in the matched group. Q-Insight uses KonIQ scores only. Zoom-IQA uses SFT.}
\label{tab:multi}
\vspace{-4pt}
\resizebox{\linewidth}{!}{\begin{tabular}{@{}lr!{\color{tabledivider}\vrule width 0.35pt}*{7}{c}!{\color{tabledivider}\vrule width 0.35pt}cc@{}}\toprule
Method & Tuned & KonIQ & SPAQ & KADID & PIPAL & LIVE-W & AGIQA & CSIQ & Ext.\ 6 & Mean\\
\midrule
\multicolumn{11}{@{}l}{\itshape Published, KonIQ-only MLLMs (full-model SFT or reinforcement learning)}\\
Compare2Score {\scriptsize\citep{compare2score}} & 8.20B & .923\textcolor{cuegray}{/}.910 & .867\textcolor{cuegray}{/}.860 & .500\textcolor{cuegray}{/}.453 & .354\textcolor{cuegray}{/}.342 & .786\textcolor{cuegray}{/}.772 & .777\textcolor{cuegray}{/}.671 & .735\textcolor{cuegray}{/}.705 & .670\textcolor{cuegray}{/}.634 & .706\textcolor{cuegray}{/}.673\\
Q-Align {\scriptsize\citep{qalign}} & 8.20B & .941\textcolor{cuegray}{/}.940 & .886\textcolor{cuegray}{/}.887 & .674\textcolor{cuegray}{/}.684 & .403\textcolor{cuegray}{/}.419 & .853\textcolor{cuegray}{/}.860 & .772\textcolor{cuegray}{/}.735 & .785\textcolor{cuegray}{/}.737 & .729\textcolor{cuegray}{/}.720 & .759\textcolor{cuegray}{/}.752\\
VisualQuality-R1 {\scriptsize\citep{vqr1}} & 8.29B & .923\textcolor{cuegray}{/}.908 & .891\textcolor{cuegray}{/}.892 & .712\textcolor{cuegray}{/}.711 & .441\textcolor{cuegray}{/}.438 & .874\textcolor{cuegray}{/}.849 & .822\textcolor{cuegray}{/}.767 & .712\textcolor{cuegray}{/}.662 & .742\textcolor{cuegray}{/}.720 & .768\textcolor{cuegray}{/}.747\\
Q-Insight {\scriptsize\citep{qinsight}} & 8.29B & .918\textcolor{cuegray}{/}.895 & .903\textcolor{cuegray}{/}.899 & .702\textcolor{cuegray}{/}.702 & .458\textcolor{cuegray}{/}.435 & .870\textcolor{cuegray}{/}.839 & .816\textcolor{cuegray}{/}.766 & .685\textcolor{cuegray}{/}.640 & .739\textcolor{cuegray}{/}.714 & .765\textcolor{cuegray}{/}.739\\
Zoom-IQA {\scriptsize\citep{zoomiqa}} & 7.62B & .938\textcolor{cuegray}{/}.922 & .902\textcolor{cuegray}{/}.900 & .701\textcolor{cuegray}{/}.700 & .468\textcolor{cuegray}{/}.465 & .887\textcolor{cuegray}{/}.870 & .816\textcolor{cuegray}{/}.765 & .797\textcolor{cuegray}{/}.754 & .762\textcolor{cuegray}{/}.742 & .787\textcolor{cuegray}{/}.768\\
IQA-T1 {\scriptsize\citep{iqat1}} & 4.44B & .942\textcolor{cuegray}{/}.925 & .905\textcolor{cuegray}{/}.908 & .686\textcolor{cuegray}{/}.708 & .480\textcolor{cuegray}{/}.490 & .888\textcolor{cuegray}{/}.860 & .816\textcolor{cuegray}{/}.754 & .850\textcolor{cuegray}{/}.840 & .771\textcolor{cuegray}{/}.760 & .795\textcolor{cuegray}{/}.784\\
\midrule[.3pt]
\multicolumn{11}{@{}l}{\itshape Matched KonIQ runs on frozen Qwen2.5-VL-7B (15M visual+merger + 80.74M decoder LoRA, epoch 3)}\\
Base {\scriptsize\citep{qwen}} & 0 & \underline{.701}\textcolor{cuegray}{/}.617 & .856\textcolor{cuegray}{/}.857 & .544\textcolor{cuegray}{/}.480 & .424\textcolor{cuegray}{/}.431 & .782\textcolor{cuegray}{/}.732 & \underline{.812}\textcolor{cuegray}{/}.749 & .685\textcolor{cuegray}{/}.574 & .684\textcolor{cuegray}{/}.637 & .686\textcolor{cuegray}{/}.634\\
LoRA (15M) {\scriptsize\citep{lora}} & 14.85M & \textbf{.956}\textcolor{cuegray}{/}\textbf{.944} & .898\textcolor{cuegray}{/}\underline{.899} & .669\textcolor{cuegray}{/}.662 & \underline{.503}\textcolor{cuegray}{/}\underline{.483} & \textbf{.895}\textcolor{cuegray}{/}\underline{.867} & .804\textcolor{cuegray}{/}\textbf{.755} & \underline{.721}\textcolor{cuegray}{/}\underline{.677} & .748\textcolor{cuegray}{/}.724 & .778\textcolor{cuegray}{/}.755\\
Token relay (15M) {\scriptsize (Ours)} & 14.78M & \textbf{.956}\textcolor{cuegray}{/}\underline{.942} & \underline{.899}\textcolor{cuegray}{/}\underline{.899} & \underline{.674}\textcolor{cuegray}{/}\underline{.670} & \textbf{.524}\textcolor{cuegray}{/}\textbf{.501} & .891\textcolor{cuegray}{/}.865 & .804\textcolor{cuegray}{/}.744 & .716\textcolor{cuegray}{/}.674 & \underline{.751}\textcolor{cuegray}{/}\underline{.726} & \underline{.781}\textcolor{cuegray}{/}\underline{.757}\\
Spatial relay (15M) {\scriptsize (Ours)} & 14.79M & \textbf{.956}\textcolor{cuegray}{/}\textbf{.944} & \textbf{.901}\textcolor{cuegray}{/}\textbf{.902} & \textbf{.685}\textcolor{cuegray}{/}\textbf{.681} & .455\textcolor{cuegray}{/}.449 & \underline{.894}\textcolor{cuegray}{/}\textbf{.868} & \textbf{.815}\textcolor{cuegray}{/}\underline{.750} & \textbf{.796}\textcolor{cuegray}{/}\textbf{.761} & \textbf{.758}\textcolor{cuegray}{/}\textbf{.735} & \textbf{.786}\textcolor{cuegray}{/}\textbf{.765}\\
\bottomrule\end{tabular}}

\par\vspace{-4pt}
\end{table*}
We apply the same selection rule to each encoder and fit separate KonIQ ridge predictors at the intermediate, native and protected outputs (Table~\ref{tab:frozen-transfer}). Validation selects block~14 for both CLIP resolutions, block~17 for DINOv2 and block~12 for SigLIP. We protect the CLS token in CLIP and DINOv2 and every patch token in SigLIP. All four configurations improve in seven-dataset mean PLCC and SRCC, with external SRCC gains from 0.013 to 0.136 (all paired 95\% CIs above zero).

The change from the source-selected intermediate readout to the native output varies across encoders. DINOv2 shows the largest drop in external SRCC (0.687 to 0.521). Protection recovers 82\% of this drop at the calibrated gain (0.658) and slightly more at unit gain (0.662). In CLIP-336, external SRCC falls from 0.721 to 0.703, whereas it rises from 0.706 to 0.714 in CLIP-224 and from 0.714 to 0.721 in SigLIP. In both CLIP models and SigLIP, the calibrated readout exceeds both the intermediate and native readouts. For SigLIP, unit-gain protection improves external SRCC by 0.004 over the native output, and the improvement reaches 0.013 at $g_*=4.47$ (Table~\ref{tab:depth}).

CSIQ gains most in three configurations and LIVE Challenge in CLIP-336 (0.776 to 0.857). On KADID, protection raises DINOv2 SRCC from 0.322 to 0.563 but lowers SRCC by 0.059 for CLIP-224, 0.016 for CLIP-336 and 0.003 for SigLIP (Table~\ref{tab:encoder-domains}).

\subsection{Quality scoring with Qwen2.5-VL}\label{sec:mllmexp}

\subsubsection{Matched-budget adaptation on KonIQ}
Training-free projection of block-18 ridge scores into Qwen2.5-VL's frozen merger lifts external SRCC from 0.6535 to 0.6921 (Section~\ref{sec:relay}), confirming late dilution while trailing full MLLMs because the decoder reads discrete rating tokens. We therefore test learned relays on the same 7,046 KonIQ images with identical pair batches, ten-prompt sampling without prefix cross-entropy, FP32 master weights, a frozen 8.29B backbone, and shared rank-32 decoder LoRA (80.74M), evaluated at epoch three on 15,884 test images (Table~\ref{tab:multi}). At a matched 15M visual+merger budget (95.5M total, 1.15\% of 8.29B), \emph{LoRA (15M)} adds rank-20 vision and rank-48 merger LoRA (14.85M), matched against \emph{Token relay (15M)} (14.78M) and \emph{Spatial relay (15M)} (14.79M); Section~\ref{sec:ablations} ablates the 6M budget (86.6M total) and relay modules.

\subsubsection{Transfer and complementary strengths}
\begin{table*}[!t]
\small\renewcommand{\arraystretch}{0.86}
\begin{minipage}[t]{\columnwidth}
\centering\setlength{\tabcolsep}{1.3pt}
\caption{CLIP-336 \citep{clip}. Each tower uses a KonIQ ridge. CIFAR-100 changes are in points from native accuracy.}
\label{tab:recognition-clip}
\vspace{-4pt}
\begin{tabular*}{\linewidth}{@{\extracolsep{\fill}}l!{\color{tabledivider}\vrule width 0.35pt}rr!{\color{tabledivider}\vrule width 0.35pt}rr@{}}\toprule
 & \multicolumn{2}{c}{IQA (7 sets)} & \multicolumn{2}{c}{CIFAR-100 $\Delta$}\\
\cmidrule(lr){2-3}\cmidrule(lr){4-5}
Adaptation & PLCC & SRCC & Zero-shot & Probe\\
\midrule
Native & 0.758 & 0.725 & 0.00 & 0.00\\
Scalar tuning & \underline{0.806} & \textbf{0.784} & $-46.55$ & $-20.88$\\
Short-text tuning & 0.803 & 0.780 & $-37.08$ & $-23.10$\\
RALI {\scriptsize\citep{rali}} & 0.791 & 0.766 & $-35.79$ & $-18.78$\\
\midrule[.3pt]
Block 14 {\scriptsize (Ours)} & 0.801 & 0.770 & $-1.36$ & $-0.26$\\
Block 18 {\scriptsize (Ours)} & \textbf{0.813} & \underline{0.782} & $-0.76$ & $-0.16$\\
\bottomrule\end{tabular*}

\end{minipage}\hfill%
\begin{minipage}[t]{\columnwidth}
\centering\setlength{\tabcolsep}{1.1pt}\renewcommand{\arraystretch}{1.14}
\caption{Qwen2.5-VL \citep{qwen} at 15M visual budget. ImageNet-100 changes are in points from the base model.}
\label{tab:recognition-qwen}
\vspace{-4pt}
\resizebox{\linewidth}{!}{\begin{tabular}{@{}l!{\color{tabledivider}\vrule width 0.35pt}rr!{\color{tabledivider}\vrule width 0.35pt}rrr@{}}\toprule
 & \multicolumn{2}{c}{IQA (7 sets)} & \multicolumn{3}{c}{ImageNet-100 $\Delta$}\\
\cmidrule(lr){2-3}\cmidrule(lr){4-6}
Adaptation & PLCC & SRCC & Patch & Merger & Answer\\
\midrule
Base & 0.686 & 0.634 & 0.00 & 0.00 & 0.00\\
LoRA (15M) & 0.778 & 0.755 & $-3.24$ & $-0.74$ & $+0.20$\\
\midrule[.3pt]
Token relay (15M) {\scriptsize (Ours)} & \underline{0.781} & \underline{0.757} & $-0.18$ & $-0.22$ & $0.00$\\
Spatial relay (15M) {\scriptsize (Ours)} & \textbf{0.786} & \textbf{0.765} & $-1.28$ & $-0.98$ & $0.00$\\
\bottomrule\end{tabular}}

\end{minipage}
\par\vspace{-11pt}
\end{table*}
At epoch three, LoRA (15M) raises external PLCC/SRCC from 0.684/0.637 to 0.748/0.724 (Table~\ref{tab:multi}). Spatial relay reaches 0.758/0.735, improving external SRCC over LoRA by $0.0112$ (paired 95\% CI $[0.0065,0.0156]$). Token relay reaches 0.751/0.726, a difference of $+0.0018$ in SRCC ($[-0.0012,+0.0048]$). At epoch four, the corresponding SRCC differences are $+0.0105$ for Spatial relay and $-0.0029$ for Token relay (Appendix~\ref{app:multi}).

The largest gains over LoRA at epoch three occur on different datasets. Spatial relay reaches 0.796/0.761 PLCC/SRCC across all of CSIQ, gaining $0.0831$ SRCC over LoRA ($[0.0616,0.1039]$). Token relay reaches 0.524/0.501 on PIPAL, gaining $0.0181$ ($[0.0110,0.0254]$). On KADID, Spatial relay ranks color shifts more accurately than Token relay (0.441 vs.\ 0.333 SRCC), while Token relay leads on quantization (0.752 vs.\ 0.388). Appendix~\ref{app:multi} examines how the dataset mix affects the external mean.

Over all seven datasets, the epoch-three mean SRCCs of Token relay (0.757) and Spatial relay (0.765) exceed the published means for Compare2Score, Q-Align, VisualQuality-R1 and score-only Q-Insight (0.673--0.752). Zoom-IQA and tool-augmented IQA-T1 report 0.768 and 0.784, respectively.

\subsection{Object recognition after quality adaptation}\label{sec:recognition}

On CLIP-336, the original text classifier measures alignment with class names. A linear probe refitted on each tower measures how well a new classifier can separate the same CIFAR-100 classes. We also refit the KonIQ ridge predictor on each tower, including RALI, to compare quality scores under a common readout (Table~\ref{tab:recognition-clip}).

Scalar fine-tuning and the exploratory block-18 configuration reach similar seven-dataset mean SRCC (0.784 and 0.782). Scalar tuning cuts zero-shot accuracy by 46.55 percentage points and refitted probe accuracy by 20.88 points; short-prompt tuning and RALI also lose 23.10 and 18.78 points on the probe. Quality tuning alters both image--text alignment and linear class separability. Block-18 protection limits these losses to 0.76/0.16 points and KonIQ-selected block~14 to 1.36/0.26 points. For CLIP-224, calibrated protection costs 6.48 zero-shot points, compared with 0.23 at unit gain. Across all four protected encoders, refitted ImageNet-100 accuracy drops by 0.08--0.86 points (Table~\ref{tab:encoder-domains}).

In Qwen, we fit five-fold ImageNet-100 probes to the mean patch and merger features (Table~\ref{tab:recognition-qwen}). At 15M, LoRA reduces probe accuracy by 3.24 and 0.74 percentage points, respectively. Token relay limits these losses to 0.18 and 0.22 points. Spatial relay reduces the patch loss to 1.28 points but incurs a larger merger loss than LoRA (0.98 points). Four-choice ImageNet-100 accuracy stays within 98.9\%--99.1\% (98.9\% base). On KADID, overall four-choice distortion accuracy rises from 52.6\% to 69.1\%--70.8\%, with different trends by distortion family (Appendix~\ref{app:multi}).

\subsection{Ablations of protection and multimodal relays}\label{sec:ablations}

\begin{figure}[!t]
\vspace{-4pt}
\centering
\includegraphics[width=0.68\columnwidth]{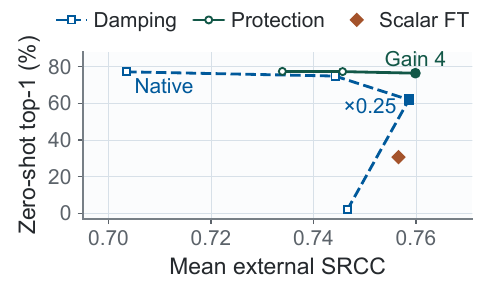}
\par\vspace{-6pt}
\caption{CLIP-336 at block 18. Filled markers show damping (0.25) and rank-8 protection (gain 4).}
\label{fig:quality-category}
\vspace{-9pt}
\end{figure}

Fixing CLIP-336 at block~18 (Figure~\ref{fig:quality-category}), global damping (0.25) and rank-eight protection (gain~4) reach similar external SRCC (0.7586 vs.\ 0.7599, within 0.005 per dataset; Table~\ref{tab:anchor}), while selective protection retains 14.49 more CIFAR-100 zero-shot points (76.48\% vs.\ 61.99\%). At unit gain, protecting one direction lifts external SRCC from 0.7034 to 0.7286 and eight lifts it to 0.7339; across all four encoders, protection alone improves external SRCC, and gain calibration further helps CLIP and SigLIP (DINOv2 gains 0.141 at unit gain, 0.136 calibrated; Table~\ref{tab:depth}). Expanding rank from 8 to 32 raises KonIQ SRCC while lowering external SRCC (0.7599 to 0.7542 at gain~4) and accuracy (76.48\% to 72.90\%; Table~\ref{tab:controls}), mirroring Section~\ref{sec:overshoot}.

\begin{table}[!t]
\centering\footnotesize\setlength{\tabcolsep}{1.6pt}\renewcommand{\arraystretch}{0.88}
\caption{Qwen2.5-VL 6M ablations (86.6M total, epoch 3).}
\label{tab:qwen-ablation6m}
\vspace{-4pt}
\resizebox{\linewidth}{!}{\begin{tabular}{@{}l!{\color{tabledivider}\vrule width 0.35pt}cc!{\color{tabledivider}\vrule width 0.35pt}rr@{}}\toprule
 & \multicolumn{2}{c}{IQA (PLCC/SRCC)} & \multicolumn{2}{c}{IN-100 $\Delta$}\\
\cmidrule(lr){2-3}\cmidrule(lr){4-5}
6M variant (5.87--5.89M) & Ext.\ 6 & Mean & Patch & Merger\\
\midrule
LoRA & .746\textcolor{cuegray}{/}\underline{.724} & .776\textcolor{cuegray}{/}\textbf{.756} & $-4.10$ & $-2.12$\\
LoRA + anchor & .739\textcolor{cuegray}{/}.715 & .770\textcolor{cuegray}{/}.747 & $-0.28$ & $-0.14$\\
Token relay (frz.\ L1--12) & \underline{.751}\textcolor{cuegray}{/}.721 & \underline{.779}\textcolor{cuegray}{/}.751 & $+0.26$ & $0.00$\\
Token relay (full) & \textbf{.753}\textcolor{cuegray}{/}\textbf{.725} & \textbf{.781}\textcolor{cuegray}{/}\underline{.755} & $-0.42$ & $-0.22$\\
\bottomrule\end{tabular}}

\par\vspace{-15pt}
\end{table}

At the 6M visual and merger budget (86.6M total), adding dual cosine anchors to LoRA reduces the ImageNet-100 patch and merger probe losses from 4.10/2.12 to 0.28/0.14 percentage points, while lowering external SRCC from 0.724 to 0.715 (Table~\ref{tab:qwen-ablation6m}). The single-exit relay with blocks~1--12 frozen reaches 0.721 external SRCC with no merger probe loss. The full Token relay improves on this variant by $0.0038$ ($[0.0005,0.0070]$). It enables LoRA in blocks~1--12 and changes the rank allocation, relay exits, photometric features and anchoring loss together. Against plain LoRA at epoch three, its external SRCC difference is $+0.0007$ ($[-0.0028,+0.0037]$).

Increasing the visual and merger budget from 6M to 15M changes epoch-three external SRCC little for LoRA (0.724 at both budgets) and Token relay (0.725 to 0.726). For Token relay, the patch probe loss falls from 0.42 to 0.18 points and PIPAL SRCC rises from 0.497 to 0.501. At epoch four, Token relay trails plain LoRA by about 0.003 external SRCC at both budgets (Appendix~\ref{app:multi}).

\section{Conclusion}\label{sec:limits}
Intermediate features of pretrained vision encoders carry perceptual quality cues whose accessibility at the final readout varies across encoders. Across three quality-alignment objectives on CLIP, fine-tuning alters late residual writes along an intermediate quality direction while degrading image--text alignment and linear class separability. Protecting selected intermediate coordinates improves mean external SRCC in four frozen encoder configurations. On CLIP-336, the source-selected block-14 configuration reaches 0.770 mean SRCC across seven datasets, within 0.009 of published RALI, and retains 75.85\% CIFAR-100 zero-shot accuracy. On KonIQ-trained Qwen2.5-VL at epoch three, the spatial relay improves mean external SRCC over matched-budget LoRA, largely through its gain on CSIQ. The token relay has a similar external mean to LoRA, with higher SRCC on PIPAL and smaller probe losses at both visual interfaces.

{\clubpenalties 3 10000 10000 0
\textbf{Limitations.} First, our interventions prioritize clean mechanistic realization over engineering optimization. In frozen vision encoders, we protect a single source-selected reference block with a fixed rank-eight subspace, a closed-form gain rule, and a linear ridge readout. The exploratory block-18 comparison varies both depth and gain. A controlled sweep could separate their effects across distortion families. Second, whereas recent MLLM-based IQA research largely explores how weakly supervised fine-tuning---using preference rankings, synthetic degradations, or reinforcement learning---can push the assessment ceiling, our multimodal experiments compare complete adaptation designs on a single backbone (Qwen2.5-VL-7B) trained solely on KonIQ-10k. Combining interface-preserving token and spatial relays with weakly supervised or reinforcement-learning pipelines across broader MLLM families remains an open direction for future work.\par}

\section*{AI Use Statement}
OpenAI ChatGPT assisted with English drafting, organization of the experiments, comparison of reported values with code and saved results, and manuscript formatting. The authors take responsibility for the final manuscript, code, results, and conclusions.
\section*{Impact Statement}
Image quality scores can influence which images a restoration system selects or which examples enter a training set. The same assessor can improve its mean ranking while becoming less sensitive to a particular distortion. Reporting per-domain scores and the behavior of existing visual interfaces makes those changes visible.
\bibliography{references}

\begin{thebibliography}{39}
\providecommand{\natexlab}[1]{#1}
\providecommand{\url}[1]{\texttt{#1}}
\expandafter\ifx\csname urlstyle\endcsname\relax
  \providecommand{\doi}[1]{doi: #1}\else
  \providecommand{\doi}{doi: \begingroup \urlstyle{rm}\Url}\fi

\bibitem[Agnolucci et~al.(2024)Agnolucci, Galteri, Bertini, and Bimbo]{arniqa}
Agnolucci, L., Galteri, L., Bertini, M., and Bimbo, A.~D.
\newblock {ARNIQA: Learning Distortion Manifold for Image Quality Assessment}.
\newblock In \emph{WACV}, 2024.

\bibitem[Bai et~al.(2025)Bai, Chen, Liu, Wang, Ge, Song, Dang, Wang, Wang,
  Tang, Zhong, Zhu, Yang, Li, Wan, Wang, Ding, Fu, Xu, Ye, Zhang, Xie, Cheng,
  Zhang, Yang, Xu, and Lin]{qwen}
Bai, S., Chen, K., Liu, X., Wang, J., Ge, W., Song, S., Dang, K., Wang, P.,
  Wang, S., Tang, J., Zhong, H., Zhu, Y., Yang, M., Li, Z., Wan, J., Wang, P.,
  Ding, W., Fu, Z., Xu, Y., Ye, J., Zhang, X., Xie, T., Cheng, Z., Zhang, H.,
  Yang, Z., Xu, H., and Lin, J.
\newblock {Qwen2.5-VL Technical Report}.
\newblock Technical Report 2502.13923, arXiv, 2025.

\bibitem[Bhalla et~al.(2024)Bhalla, Oesterling, Srinivas, Calmon, and
  Lakkaraju]{bhalla2024splice}
Bhalla, U., Oesterling, A., Srinivas, S., Calmon, F.~P., and Lakkaraju, H.
\newblock {Interpreting CLIP with Sparse Linear Concept Embeddings (SpLiCE)}.
\newblock In \emph{NeurIPS}, 2024.

\bibitem[Chen et~al.(2024)Chen, Mo, Hou, Wu, Liao, Sun, Yan, and Lin]{topiq}
Chen, C., Mo, J., Hou, J., Wu, H., Liao, L., Sun, W., Yan, Q., and Lin, W.
\newblock {TOPIQ: A Top-Down Approach from Semantics to Distortions for Image
  Quality Assessment}.
\newblock \emph{IEEE Transactions on Image Processing}, 33:\penalty0
  2404--2418, 2024.

\bibitem[Fang et~al.(2020)Fang, Zhu, Zeng, Ma, and Wang]{spaq}
Fang, Y., Zhu, H., Zeng, Y., Ma, K., and Wang, Z.
\newblock {Perceptual Quality Assessment of Smartphone Photography}.
\newblock In \emph{CVPR}, 2020.

\bibitem[Gandelsman et~al.(2024)Gandelsman, Efros, and
  Steinhardt]{gandelsman2024decomposition}
Gandelsman, Y., Efros, A.~A., and Steinhardt, J.
\newblock Interpreting {CLIP}'s image representation via text-based
  decomposition.
\newblock In \emph{ICLR}, 2024.

\bibitem[Gandelsman et~al.(2025)Gandelsman, Efros, and
  Steinhardt]{gandelsman2025secondorder}
Gandelsman, Y., Efros, A.~A., and Steinhardt, J.
\newblock Interpreting the second-order effects of neurons in {CLIP}.
\newblock In \emph{ICLR}, 2025.

\bibitem[Ghadiyaram \& Bovik(2016)Ghadiyaram and Bovik]{livew}
Ghadiyaram, D. and Bovik, A.~C.
\newblock {Massive Online Crowdsourced Study of Subjective and Objective
  Picture Quality}.
\newblock \emph{IEEE Transactions on Image Processing}, 2016.

\bibitem[Ghiasi et~al.(2022)Ghiasi, Kazemi, Borgnia, Reich, Shu, Goldblum,
  Wilson, and Goldstein]{ghiasi2022visual}
Ghiasi, A., Kazemi, H., Borgnia, E., Reich, S., Shu, M., Goldblum, M., Wilson,
  A.~G., and Goldstein, T.
\newblock What do vision transformers learn? a visual exploration.
\newblock Technical Report 2212.06727, arXiv, 2022.

\bibitem[Goh et~al.(2021)Goh, Cammarata, Voss, Carter, Petrov, Schubert,
  Radford, and Olah]{goh2021multimodal}
Goh, G., Cammarata, N., Voss, C., Carter, S., Petrov, M., Schubert, L.,
  Radford, A., and Olah, C.
\newblock Multimodal neurons in artificial neural networks.
\newblock \emph{Distill}, 2021.

\bibitem[Gu et~al.(2020)Gu, Cai, Chen, Ye, Ren, and Dong]{pipal}
Gu, J., Cai, H., Chen, H., Ye, X., Ren, J.~S., and Dong, C.
\newblock {PIPAL: A Large-Scale Image Quality Assessment Dataset for Perceptual
  Image Restoration}.
\newblock In \emph{ECCV}, 2020.

\bibitem[He et~al.(2022)He, Chen, Xie, Li, Dollár, and Girshick]{mae}
He, K., Chen, X., Xie, S., Li, Y., Dollár, P., and Girshick, R.
\newblock {Masked Autoencoders Are Scalable Vision Learners}.
\newblock In \emph{CVPR}, 2022.

\bibitem[Hosu et~al.(2020)Hosu, Lin, Sziranyi, and Saupe]{koniq}
Hosu, V., Lin, H., Sziranyi, T., and Saupe, D.
\newblock {KonIQ-10k: An ecologically valid database for deep learning of blind
  image quality assessment}.
\newblock \emph{IEEE Transactions on Image Processing}, 2020.

\bibitem[Hu et~al.(2022)Hu, Shen, Wallis, Allen-Zhu, Li, Wang, Wang, and
  Chen]{lora}
Hu, E.~J., Shen, Y., Wallis, P., Allen-Zhu, Z., Li, Y., Wang, S., Wang, L., and
  Chen, W.
\newblock {LoRA: Low-Rank Adaptation of Large Language Models}.
\newblock In \emph{ICLR}, 2022.

\bibitem[Ke et~al.(2021)Ke, Wang, Wang, Milanfar, and Yang]{musiq}
Ke, J., Wang, Q., Wang, Y., Milanfar, P., and Yang, F.
\newblock {MUSIQ: Multi-Scale Image Quality Transformer}.
\newblock In \emph{ICCV}, 2021.

\bibitem[Larson \& Chandler(2010)Larson and Chandler]{csiq}
Larson, E.~C. and Chandler, D.~M.
\newblock {Most apparent distortion: full-reference image quality assessment
  and the role of strategy}.
\newblock \emph{Journal of Electronic Imaging}, 2010.

\bibitem[Li et~al.(2024)Li, Zhang, Wu, Sun, Min, Liu, Zhai, and Lin]{agiqa}
Li, C., Zhang, Z., Wu, H., Sun, W., Min, X., Liu, X., Zhai, G., and Lin, W.
\newblock {AGIQA-3K: An Open Database for AI-Generated Image Quality
  Assessment}.
\newblock \emph{IEEE Transactions on Circuits and Systems for Video
  Technology}, 2024.

\bibitem[Li et~al.(2025)Li, Zhang, Zhao, Zhang, Li, Zhang, and Zhang]{qinsight}
Li, W., Zhang, X., Zhao, S., Zhang, Y., Li, J., Zhang, L., and Zhang, J.
\newblock {Q-Insight: Understanding Image Quality via Visual Reinforcement
  Learning}.
\newblock In \emph{NeurIPS}, 2025.

\bibitem[Liang et~al.(2026)Liang, Wang, Wu, Zhou, and Loy]{zoomiqa}
Liang, G., Wang, J., Wu, Z., Zhou, S., and Loy, C.~C.
\newblock {Zoom-IQA: Image Quality Assessment with Reliable Region-Aware
  Reasoning}.
\newblock In \emph{ECCV}, pp.\  618--636, 2026.

\bibitem[Lin et~al.(2019)Lin, Hosu, and Saupe]{kadid}
Lin, H., Hosu, V., and Saupe, D.
\newblock {KADID-10k: A Large-scale Artificially Distorted IQA Database}.
\newblock \emph{2019 Eleventh International Conference on Quality of Multimedia
  Experience (QoMEX)}, 2019.

\bibitem[Oquab et~al.(2024)Oquab, Darcet, Moutakanni, Vo, Szafraniec, Khalidov,
  Fernandez, Haziza, Massa, El-Nouby, Assran, Ballas, Galuba, Howes, Huang, Li,
  Misra, Rabbat, Sharma, Synnaeve, Xu, Jegou, Mairal, Labatut, Joulin, and
  Bojanowski]{dino}
Oquab, M., Darcet, T., Moutakanni, T., Vo, H., Szafraniec, M., Khalidov, V.,
  Fernandez, P., Haziza, D., Massa, F., El-Nouby, A., Assran, M., Ballas, N.,
  Galuba, W., Howes, R., Huang, P.-Y., Li, S.-W., Misra, I., Rabbat, M.,
  Sharma, V., Synnaeve, G., Xu, H., Jegou, H., Mairal, J., Labatut, P., Joulin,
  A., and Bojanowski, P.
\newblock {DINOv2: Learning Robust Visual Features without Supervision}.
\newblock \emph{Transactions on Machine Learning Research}, 2024.

\bibitem[Park et~al.(2025)Park, Song, Kim, and Hyun]{park}
Park, J., Song, J., Kim, G., and Hyun, Y.
\newblock Text-guided patch scoring and local distortion guidance for image
  quality assessment.
\newblock In \emph{CVPR Workshops}, 2025.

\bibitem[Radford et~al.(2021)Radford, Kim, Hallacy, Ramesh, Goh, Agarwal,
  Sastry, Askell, Mishkin, Clark, Krueger, and Sutskever]{clip}
Radford, A., Kim, J.~W., Hallacy, C., Ramesh, A., Goh, G., Agarwal, S., Sastry,
  G., Askell, A., Mishkin, P., Clark, J., Krueger, G., and Sutskever, I.
\newblock {Learning Transferable Visual Models From Natural Language
  Supervision}.
\newblock In \emph{ICML}, 2021.

\bibitem[Raghu et~al.(2021)Raghu, Unterthiner, Kornblith, Zhang, and
  Dosovitskiy]{raghu2021vit}
Raghu, M., Unterthiner, T., Kornblith, S., Zhang, C., and Dosovitskiy, A.
\newblock {Do Vision Transformers See Like Convolutional Neural Networks?}
\newblock In \emph{NeurIPS}, 2021.

\bibitem[Su et~al.(2020)Su, Yan, Zhu, Zhang, Ge, Sun, and Zhang]{hyperiqa}
Su, S., Yan, Q., Zhu, Y., Zhang, C., Ge, X., Sun, J., and Zhang, Y.
\newblock {Blindly Assess Image Quality in the Wild Guided by a Self-Adaptive
  Hyper Network}.
\newblock In \emph{CVPR}, 2020.

\bibitem[Talebi \& Milanfar(2018)Talebi and Milanfar]{nima}
Talebi, H. and Milanfar, P.
\newblock {NIMA: Neural Image Assessment}.
\newblock \emph{IEEE Transactions on Image Processing}, 2018.

\bibitem[Touvron et~al.(2021)Touvron, Cord, Douze, Massa, Sablayrolles, and
  J{\'e}gou]{deit}
Touvron, H., Cord, M., Douze, M., Massa, F., Sablayrolles, A., and J{\'e}gou,
  H.
\newblock Training data-efficient image transformers \& distillation through
  attention.
\newblock In \emph{ICML}, pp.\  10347--10357, 2021.

\bibitem[Wah et~al.(2011)Wah, Branson, Welinder, Perona, and Belongie]{cub2011}
Wah, C., Branson, S., Welinder, P., Perona, P., and Belongie, S.
\newblock The {Caltech-UCSD Birds-200-2011} dataset.
\newblock Technical Report CNS-TR-2011-001, California Institute of Technology,
  2011.

\bibitem[Wang et~al.(2023)Wang, Chan, and Loy]{clipiqa}
Wang, J., Chan, K. C.~K., and Loy, C.~C.
\newblock {Exploring CLIP for Assessing the Look and Feel of Images}.
\newblock In \emph{AAAI}, 2023.

\bibitem[Wu et~al.(2024)Wu, Zhang, Zhang, Chen, Liao, Li, Gao, Wang, Zhang,
  Sun, Yan, Min, Zhai, and Lin]{qalign}
Wu, H., Zhang, Z., Zhang, W., Chen, C., Liao, L., Li, C., Gao, Y., Wang, A.,
  Zhang, E., Sun, W., Yan, Q., Min, X., Zhai, G., and Lin, W.
\newblock {Q-Align: Teaching LMMs for Visual Scoring via Discrete Text-Defined
  Levels}.
\newblock In \emph{ICML}, 2024.

\bibitem[Wu et~al.(2026)Wu, Tang, Wei, Yan, Chen, Geng, Zhang, and Chen]{iqat1}
Wu, J., Tang, J., Wei, W., Yan, Y., Chen, J., Geng, B., Zhang, L., and Chen, Q.
\newblock {IQA-T1: Tool-based Visual Evidence Reasoning for Image Quality
  Assessment}.
\newblock In \emph{ECCV}, 2026.

\bibitem[Wu et~al.(2025)Wu, Zou, Liang, Zhang, and Ma]{vqr1}
Wu, T., Zou, J., Liang, J., Zhang, L., and Ma, K.
\newblock {VisualQuality-R1: Reasoning-Induced Image Quality Assessment via
  Reinforcement Learning to Rank}.
\newblock In \emph{NeurIPS}, 2025.

\bibitem[Yang et~al.(2022)Yang, Wu, Shi, Lao, Gong, Cao, Wang, and
  Yang]{maniqa}
Yang, S., Wu, T., Shi, S., Lao, S., Gong, Y., Cao, M., Wang, J., and Yang, Y.
\newblock {MANIQA: Multi-Dimension Attention Network for No-Reference Image
  Quality Assessment}.
\newblock In \emph{CVPR Workshops}, 2022.

\bibitem[You et~al.(2025)You, Cai, Gu, Xue, and Dong]{deqa}
You, Z., Cai, X., Gu, J., Xue, T., and Dong, C.
\newblock Teaching large language models to regress accurate image quality
  scores using score distribution.
\newblock In \emph{CVPR}, pp.\  14483--14494, 2025.

\bibitem[Zhai et~al.(2023)Zhai, Mustafa, Kolesnikov, and Beyer]{siglip}
Zhai, X., Mustafa, B., Kolesnikov, A., and Beyer, L.
\newblock {Sigmoid Loss for Language Image Pre-Training}.
\newblock In \emph{ICCV}, 2023.

\bibitem[Zhang et~al.(2020)Zhang, Ma, Yan, Deng, and Wang]{dbcnn}
Zhang, W., Ma, K., Yan, J., Deng, D., and Wang, Z.
\newblock {Blind Image Quality Assessment Using a Deep Bilinear Convolutional
  Neural Network}.
\newblock \emph{IEEE Transactions on Circuits and Systems for Video
  Technology}, 2020.

\bibitem[Zhang et~al.(2023)Zhang, Zhai, Wei, Yang, and Ma]{liqe}
Zhang, W., Zhai, G., Wei, Y., Yang, X., and Ma, K.
\newblock {Blind Image Quality Assessment via Vision-Language Correspondence: A
  Multitask Learning Perspective}.
\newblock In \emph{CVPR}, 2023.

\bibitem[Zhao et~al.(2026)Zhao, Zhang, Li, Li, Zhang, Xue, and Zhang]{rali}
Zhao, S., Zhang, X., Li, W., Li, J., Zhang, L., Xue, T., and Zhang, J.
\newblock {Reasoning as Representation: Rethinking Visual Reinforcement
  Learning in Image Quality Assessment}.
\newblock In \emph{ICLR}, 2026.

\bibitem[Zhu et~al.(2024)Zhu, Wu, Li, Zhang, Chen, Zhu, Fang, Zhai, Lin, and
  Wang]{compare2score}
Zhu, H., Wu, H., Li, Y., Zhang, Z., Chen, B., Zhu, L., Fang, Y., Zhai, G., Lin,
  W., and Wang, S.
\newblock {Adaptive Image Quality Assessment via Teaching Large Multimodal
  Model to Compare}.
\newblock In \emph{NeurIPS}, 2024.

\end{thebibliography}
\bibliographystyle{icml2027}
\clearpage
\appendix
\onecolumn
\section{Implementation and Evaluation}\label{app:impl}
\subsection{Source training and test populations}
Standalone probes use KonIQ-10k \citep{koniq} as the source. The external set comprises SPAQ \citep{spaq} and LIVE Challenge \citep{livew} for authentic distortions, KADID-10k \citep{kadid} and CSIQ \citep{csiq} for synthetic distortions, PIPAL \citep{pipal} for image restoration, and AGIQA-3K \citep{agiqa} for generated images. The held-out splits in the full evaluation contain 2,010 KonIQ, 2,224 SPAQ, 1,162 LIVE Challenge, 2,000 KADID, 866 CSIQ, 4,640 PIPAL and 2,982 AGIQA images. Every macro mean gives equal weight to the participating datasets.

The ridge penalty is selected from 29 logarithmically spaced values between $10^{-2}$ and $10^5$. Within each fold, features and targets are centered by training-fold means and the intercept is unpenalized. We use five shuffled folds stratified by ten source-score bins and seed 42. The cross-encoder study chooses the state with the lowest source validation mean squared error on 7,046 KonIQ training images, calibrates output gain $g_*$ from unlabeled held-out KonIQ features (evaluated on that held-out split for source accuracy), and leaves all six external datasets untouched during fitting and calibration. Frozen protection updates zero neural encoder weights and fits only its linear basis and ridge readout. The separate common-axis experiment fixes CLIP block 18 in advance of its checkpoint comparison. Holding this reference fixed permits a comparison in the same coordinates. For protection we select $r-1$ axes from the leading 512 source principal components by absolute score correlation, concatenate the normalized predictor, then compute an orthonormal basis with QR decomposition.

\subsection{Matched CLIP training and multimodal adaptation}
The scalar and short-prompt controls update the same CLIP vision tower and visual projection. We stratify the 7,046 KonIQ training images by score and use the first split of a seven-fold partition, with 6,039 images for gradient updates and 1,007 for learning-rate and checkpoint selection by validation SRCC. Both controls select a learning rate of $1.5\times10^{-5}$, with the scalar and short-prompt checkpoints selected at epochs eight and nine, respectively. The scalar head minimizes squared error on normalized opinion scores. The prompt version uses these scores as soft labels on two text alternatives. Both objectives add $0.5(1-\mathrm{PLCC})$ computed within each batch. We refit a ridge predictor on all 7,046 training images for each selected tower and evaluate zero-shot classification with the original CLIP text classifier and the same class-name prompts.

All matched Qwen2.5-VL-7B runs train exclusively on the 7,046 KonIQ training images. We preserve the image aspect ratio, pad to a square with the processor background color, and apply bicubic resizing to $448\times448$. The $32\times32$ visual grid yields 256 merger tokens. For spatial relay, window-ordered tokens map to raster order for $3\times3$ depthwise convolutions ($d\in\{1,2\}$) and back for window attention; the token relay combines features within each merged cell and uses image-level statistics without adding 2D convolutions. Appendix~\ref{app:budgets} and Table~\ref{tab:qwen-params} itemize every trainable component.

Every matched Qwen run trains for four epochs with identical pair batches (16 image pairs per optimizer update), ten question templates without prefix cross-entropy, FP32 master weights for all learned parameters, and AdamW with 53 warm-up steps followed by cosine decay. Peak learning rates are $2.5\times10^{-4}$ for relay/readout suites, $1.5\times10^{-4}$ for vision and merger LoRA, and $6\times10^{-5}$ for decoder LoRA. Main-text tables compare epoch-three checkpoints; Appendix~\ref{app:multi} reports both epochs three and four.

The multimodal quality score is the expectation over five rating words on the model's score scale. We compute SRCC on uncalibrated scores, using average ranks for ties. For PLCC across both standalone vision encoders and multimodal models, we first fit a four-parameter logistic map within each evaluation split and then compute Pearson correlation there; source-excluded external means isolate transfer. Source-only ridge selection uses no external opinion scores. Category retention uses CLIP's original zero-shot text classifier and refitted CIFAR-100/ImageNet-100 linear probes, plus Qwen's fixed image-first four-choice ImageNet-100 questions. The ImageNet-100 probe uses 5,000 images and five stratified folds. Each fold trains a logistic classifier on the other four, with $C=10$. The reported accuracy averages held-out predictions across folds. For paired intervals, we sample test images with replacement within each dataset, recompute both models' correlations on the same draws and form their difference in the equal-domain mean. The endpoints are the 2.5th and 97.5th percentiles of 1,000 resamples. These intervals condition on the fitted checkpoints. Each image is a sampling unit, including distortions that share a reference image.

\section{Benchmark Sources and Encoder Results}\label{app:benchmark}
\subsection{Sources of the quality scores}
The vision comparison uses the KonIQ-trained NIMA, DBCNN, HyperIQA, MUSIQ, MANIQA and CLIP-IQA+ results in Table~3 of \citet{deqa}. The LIQE and RALI rows are from the single-domain comparison in \citet{rali}. Table~\ref{tab:koniq-bench} gives both correlations for all eight assessors. We use the reported correlations on the seven common datasets and compute the equal-dataset mean from those columns. Both CLIP-336 configurations and all four encoder pairs are measured on the evaluation images listed in Appendix~\ref{app:impl}.

Table~\ref{tab:recognition-clip} uses the native CLIP control from each run. Native CIFAR-100 zero-shot/probe accuracies are 77.18/82.02\% for tower tuning, 77.21/82.02\% for the cross-encoder rule and 77.24/82.14\% for fixed-reference protection. RALI receives the same refitted quality predictor as the other towers. Its benchmark entry in Table~\ref{tab:koniq-bench} uses the published scorer.

For published MLLMs trained on KonIQ without external IQA datasets, Compare2Score, Q-Align and VisualQuality-R1 follow their single-source KonIQ evaluations \citep{compare2score,qalign,vqr1,rali}, Q-Insight uses its KonIQ score-only ablation reported without external distortion data \citep{qinsight}, and Zoom-IQA and IQA-T1 follow their KonIQ benchmarks \citep{zoomiqa,iqat1}. Zoom-IQA adds region-aware reasoning and IQA-T1 invokes external perceptual analysis tools at inference. Our matched Qwen2.5-VL-7B comparisons use identical KonIQ training images, test images, optimization schedules and prompts within the same implementation.

\subsection{Total and trainable parameter counts}\label{app:budgets}
Table~\ref{tab:param-sources} identifies which parts of each vision model receive IQA gradients.
Total counts the distinct weights in the stated checkpoint and its scoring components, including unmerged adapters. For CLIP-based assessors it includes both pretrained towers. The frozen visual encoders in Table~\ref{tab:frozen-transfer} contain 303.97M weights for CLIP-224, 304.29M for CLIP-336, 304.37M for DINOv2-L and 428.23M for SigLIP-SO400M. Tuned counts the distinct neural weights with a gradient path to the IQA loss across training stages. Teachers, reference-policy copies and optimizer states are excluded. Counts use the original publication's precision or the tensor shapes of the authors' configuration.

\begin{table}[!htbp]
\vspace{3pt}
\centering\small\setlength{\tabcolsep}{5pt}\renewcommand{\arraystretch}{1.12}
\caption{Parameter accounting for the vision baselines. Counts reconstructed from original implementations refer to the stated training configuration.}
\label{tab:param-sources}
\begin{tabular*}{\linewidth}{@{\extracolsep{\fill}}>{\raggedright\arraybackslash}p{.21\linewidth}!{\color{tabledivider}\vrule width 0.35pt}>{\raggedright\arraybackslash}p{.44\linewidth}!{\color{tabledivider}\vrule width 0.35pt}>{\raggedright\arraybackslash}p{.30\linewidth}@{}}\toprule
Method & Parameters optimized for IQA & Count and provenance\\\midrule
NIMA {\footnotesize IEEE TIP 2018}\newline{\scriptsize\citep{nima}} & End-to-end CNN and output layer. The KonIQ benchmark does not identify the CNN variant. & Original Table~V gives 3.22M (MobileNet), 10.16M (Inception-v2) and 134.30M (VGG-16).\\
DBCNN {\footnotesize IEEE TCSVT 2020}\newline{\scriptsize\citep{dbcnn}} & VGG-16 features, the distortion CNN and the bilinear regressor after head warm-up. & 15,311,345 in the authors' model, all updated.\\
HyperIQA {\footnotesize CVPR 2020}\newline{\scriptsize\citep{hyperiqa}} & ResNet-50, local feature projections and the hypernetwork. The target network's image-specific weights are generated activations. & 27,375,369 across the two optimizer groups.\\
MUSIQ {\footnotesize ICCV 2021}\newline{\scriptsize\citep{musiq}} & Multiscale encoder and prediction head fine-tuned end to end. & 27M at the precision of original Table~5.\\
MANIQA {\footnotesize CVPRW (NTIRE) 2022}\newline{\scriptsize\citep{maniqa}} & The score reads ViT blocks 7 through 10. The subsequent ViT blocks, classification head and unused downsamplers lie outside its gradient path. & 114,164,578 active out of 135,747,530 registered weights.\\
CLIP-IQA+ {\footnotesize AAAI 2023}\newline{\scriptsize\citep{clipiqa}} & One shared context for the two antonyms in the authors' KonIQ configuration. & 8,192 context weights in a 102,015,329-weight scorer.\\
LIQE {\footnotesize CVPR 2023}\newline{\scriptsize\citep{liqe}} & Both CLIP ViT-B/32 encoders. The single-source script fixes the scalar logit scale. & 151,277,312 of 151,277,313 weights.\\
RALI {\footnotesize ICLR 2026}\newline{\scriptsize\citep{rali}} & The stated visual alignment recipe and the released prototype scorer. The release has 240 prototype vectors and one score per vector. & 304,293,888 visual weights plus $240(512+1)$ trained scorer weights. The released checkpoint includes the frozen text branch and PCA transform.\\
\bottomrule\end{tabular*}
\vspace{4pt}
\end{table}

RALI and our CLIP-336 configuration use the same 427,944,193-weight pretrained architecture, including 304,293,888 visual weights. The complete RALI checkpoint and scorer register 428,461,298 weights, including the frozen text encoder. The rank-eight CLIP predictor stores a $1024\times8$ basis and 769 affine readout coefficients fitted to KonIQ training scores, plus one gain calibrated on unlabeled KonIQ features. The complete calibrated model contains 427,953,155 weights and coefficients. With the gain fixed at four, the model stores 427,953,154 weights and fitted coefficients. Scoring an image uses only the vision side in both methods. With the text branch and its contrastive scale omitted, the scoring paths occupy approximately 304.81M and 304.30M weights, respectively.

For published MLLMs, Compare2Score and Q-Align update the full mPLUG-Owl2-7B architecture (8.20B parameters) \citep{compare2score,qalign}, while VisualQuality-R1 and Q-Insight perform complete-policy updates on Qwen2.5-VL-7B (8.29B parameters) \citep{qwen,vqr1,qinsight}. Zoom-IQA supplies a supervised fine-tuning configuration updating 7,615,616,512 Qwen2.5-VL-7B language weights while freezing the visual tower and merger \citep{zoomiqa}, without specifying which weights its reinforcement stage updates. IQA-T1 applies supervised fine-tuning and GRPO to Qwen3-VL-4B-Instruct (4.44B parameters) \citep{iqat1}. All of our matched KonIQ Qwen runs freeze all 8.29B base weights (verified zero parameter drift) and share the same 80,740,352-parameter rank-32 language LoRA. Vision and merger budgets are strictly matched at 6M (LoRA: 5,878,784; Token relay: 5,871,268) and 15M (LoRA: 14,848,512; Token relay: 14,777,796; Spatial relay: 14,792,480), itemized in Table~\ref{tab:qwen-params}.

\subsection{What does output amplification add?}\label{app:encoder-details}
Unit gain isolates the effect of protecting the subspace through the remaining blocks. For the calibrated intervention we then multiply its coordinates immediately before the ordinary output head, sending $h+(g_*-1)UU^\top h$ to the final normalization. The gain compensates for two measurable changes between the reference and the head. Let $\kappa$ be the ratio of the mean final-block feature norm to the mean reference norm in the native tower, using CLS in CLIP and DINOv2 and the patch mean in SigLIP. Let $\eta$ measure the head's sensitivity along the unit ridge direction $u$. We use the same rule for all four configurations,
\[
g_*=\min\{6,\max\{1,\kappa/\max(\eta,0.25)\}\}.
\]
For CLIP, $\eta=\lVert Wu\rVert_2/\lVert W\rVert_2$, where $W$ is the visual projection and the denominator is its spectral norm. For DINOv2, with final layer-normalization scale $\gamma$, we use $\eta=\lVert\gamma\odot u\rVert_2/\lVert\gamma\rVert_\infty$. For SigLIP we add $0.5u$ to every final patch and measure the change in the pooled output. We divide its mean norm by that obtained with the same step along a fixed random unit direction on the same 256 images. The rule reaches its upper bound of six in both CLIP encoders and in DINOv2. SigLIP gives 4.47.

The reference, the basis $U$ and the final ridge predictor all use human scores on the 7,046 KonIQ training images. The norm ratio uses unlabeled images from the held-out KonIQ split, as does the SigLIP head measurement. The KonIQ column therefore includes images used for unsupervised calibration. All six external datasets are held out from fitting and calibration. A tuned count of zero means that the IQA procedure updates no neural weights by gradient descent.

\begin{table}[!htbp]
\vspace{5pt}
\centering\small\setlength{\tabcolsep}{3pt}
\caption{Output gain at fixed rank and reference within each encoder. $\Delta_{\mathrm{gain}}$ subtracts unit-gain SRCC from calibrated SRCC in the seven-dataset mean. The last two columns give changes relative to the native output on the six external datasets, with paired 95\% image-bootstrap intervals.}
\label{tab:depth}
\begin{tabular*}{\linewidth}{@{\extracolsep{\fill}}l!{\color{tabledivider}\vrule width 0.35pt}rrrr!{\color{tabledivider}\vrule width 0.35pt}rr@{}}\toprule
 & \multicolumn{4}{c}{Seven-dataset mean SRCC} & \multicolumn{2}{c}{External change vs.\ native [95\% CI]}\\
\cmidrule(lr){2-5}\cmidrule(lr){6-7}
Encoder & Native & $g=1$ & $g_*$ & $\Delta_{\mathrm{gain}}$ & $g=1$ & $g_*$\\
\midrule
CLIP-L/14, 224 & 0.7324 & 0.7543 & 0.7623 & $+0.0080$ & +0.018 [0.013, 0.024] & +0.023 [0.016, 0.030]\\
CLIP-L/14, 336 & 0.7254 & 0.7595 & 0.7698 & $+0.0103$ & +0.033 [0.026, 0.039] & +0.041 [0.033, 0.048]\\
DINOv2-L & 0.5520 & 0.6940 & 0.6894 & $-0.0046$ & +0.141 [0.128, 0.153] & +0.136 [0.124, 0.149]\\
SigLIP-SO400M & 0.7435 & 0.7467 & 0.7557 & $+0.0090$ & +0.004 [0.002, 0.006] & +0.013 [0.010, 0.015]\\
\bottomrule\end{tabular*}

\vspace{6pt}
\end{table}

Protection at unit gain improves the native seven-dataset mean for every encoder (Table~\ref{tab:depth}). Amplification adds 0.0080 for CLIP-224, 0.0103 for CLIP-336 and 0.0090 for SigLIP. In DINOv2 the mean falls from 0.6940 to 0.6894. Its gain of six reduces SRCC on KADID, PIPAL and CSIQ relative to unit gain. The mean also conceals differences across datasets. CLIP-336 gains on CSIQ (0.702 to 0.775) and loses on KADID (0.726 to 0.710) relative to its native output. The calibration rule targets feature scale and head sensitivity. Neither quantity measures agreement with human rankings on a new dataset.

\begin{table}[!t]
\centering\footnotesize\setlength{\tabcolsep}{1.5pt}
\caption{Intermediate, native and protected readouts by dataset. Ext.\ avg.\ averages the six datasets outside KonIQ. For SigLIP at unit gain only SRCC was available. IN100 gives five-fold ImageNet-100 linear-probe accuracy and CIFAR gives zero-shot accuracy with CLIP's text classifier, both in percent.}
\label{tab:encoder-domains}
\begin{tabular*}{\linewidth}{@{\extracolsep{\fill}}ll!{\color{tabledivider}\vrule width 0.35pt}*{7}{r}!{\color{tabledivider}\vrule width 0.35pt}r!{\color{tabledivider}\vrule width 0.35pt}rr@{}}\toprule
Readout & Metric & KonIQ & SPAQ & KADID & PIPAL & LIVE-W & AGIQA & CSIQ & Ext. avg. & IN100 & CIFAR\\
\midrule
\multicolumn{12}{@{}l}{\itshape CLIP-L/14, 224 \quad {\scriptsize ICML 2021 \citep{clip}}}\\
Intermediate & PLCC & 0.937 & 0.893 & 0.661 & 0.427 & 0.867 & 0.794 & 0.765 & 0.735 & --- & ---\\
 & SRCC & 0.918 & 0.892 & 0.646 & 0.432 & 0.819 & 0.702 & 0.745 & 0.706 &  & \\
Ordinary & PLCC & 0.877 & 0.854 & 0.750 & 0.528 & 0.826 & 0.778 & 0.725 & 0.743 & 93.96 & 78.01\\
 & SRCC & 0.845 & 0.846 & 0.744 & 0.502 & 0.791 & 0.695 & 0.704 & 0.714 &  & \\
Rank 8, gain 1 & PLCC & 0.917 & 0.885 & 0.718 & 0.544 & 0.876 & 0.780 & 0.782 & 0.764 & 93.94 & 77.78\\
 & SRCC & 0.890 & 0.880 & 0.706 & 0.521 & 0.844 & 0.685 & 0.754 & 0.732 &  & \\
Rank 8, gain 6 & PLCC & 0.934 & 0.893 & 0.700 & 0.519 & 0.885 & 0.801 & 0.797 & 0.766 & 93.10 & 71.53\\
 & SRCC & 0.916 & 0.891 & 0.685 & 0.511 & 0.845 & 0.716 & 0.771 & 0.737 &  & \\
\midrule[.3pt]
\multicolumn{12}{@{}l}{\itshape CLIP-L/14, 336 \quad {\scriptsize ICML 2021 \citep{clip}}}\\
Intermediate & PLCC & 0.944 & 0.894 & 0.674 & 0.465 & 0.881 & 0.817 & 0.793 & 0.754 & --- & ---\\
 & SRCC & 0.928 & 0.892 & 0.662 & 0.453 & 0.847 & 0.707 & 0.763 & 0.721 &  & \\
Ordinary & PLCC & 0.887 & 0.860 & 0.730 & 0.502 & 0.809 & 0.795 & 0.724 & 0.737 & 93.94 & 77.21\\
 & SRCC & 0.857 & 0.851 & 0.726 & 0.474 & 0.776 & 0.692 & 0.702 & 0.703 &  & \\
Rank 8, gain 1 & PLCC & 0.923 & 0.890 & 0.718 & 0.547 & 0.876 & 0.813 & 0.794 & 0.773 & 93.94 & 77.30\\
 & SRCC & 0.898 & 0.885 & 0.707 & 0.529 & 0.842 & 0.691 & 0.764 & 0.736 &  & \\
Rank 8, gain 6 & PLCC & 0.940 & 0.895 & 0.718 & 0.530 & 0.891 & 0.824 & 0.809 & 0.778 & 93.46 & 75.85\\
 & SRCC & 0.924 & 0.893 & 0.710 & 0.515 & 0.857 & 0.716 & 0.775 & 0.744 &  & \\
Rank 12, gain 6 & PLCC & 0.940 & 0.895 & 0.720 & 0.525 & 0.891 & 0.823 & 0.808 & 0.777 & 93.40 & 75.79\\
 & SRCC & 0.924 & 0.893 & 0.712 & 0.509 & 0.857 & 0.714 & 0.771 & 0.743 &  & \\
\midrule[.3pt]
\multicolumn{12}{@{}l}{\itshape DINOv2-L \quad {\scriptsize TMLR 2024 \citep{dino}}}\\
Intermediate & PLCC & 0.939 & 0.892 & 0.640 & 0.497 & 0.858 & 0.742 & 0.765 & 0.732 & --- & ---\\
 & SRCC & 0.925 & 0.889 & 0.608 & 0.489 & 0.825 & 0.637 & 0.674 & 0.687 &  & \\
Ordinary & PLCC & 0.775 & 0.794 & 0.358 & 0.351 & 0.693 & 0.743 & 0.533 & 0.579 & 94.88 & ---\\
 & SRCC & 0.737 & 0.788 & 0.322 & 0.326 & 0.667 & 0.635 & 0.388 & 0.521 &  & \\
Rank 8, gain 1 & PLCC & 0.911 & 0.883 & 0.619 & 0.441 & 0.831 & 0.750 & 0.742 & 0.711 & 94.78 & ---\\
 & SRCC & 0.885 & 0.879 & 0.579 & 0.433 & 0.796 & 0.628 & 0.658 & 0.662 &  & \\
Rank 8, gain 6 & PLCC & 0.908 & 0.884 & 0.607 & 0.435 & 0.838 & 0.760 & 0.735 & 0.710 & 94.80 & ---\\
 & SRCC & 0.880 & 0.879 & 0.563 & 0.425 & 0.800 & 0.637 & 0.641 & 0.658 &  & \\
\midrule[.3pt]
\multicolumn{12}{@{}l}{\itshape SigLIP-SO400M \quad {\scriptsize ICCV 2023 \citep{siglip}}}\\
Intermediate & PLCC & 0.931 & 0.895 & 0.655 & 0.476 & 0.884 & 0.743 & 0.791 & 0.741 & --- & ---\\
 & SRCC & 0.916 & 0.892 & 0.636 & 0.458 & 0.853 & 0.690 & 0.756 & 0.714 &  & \\
Ordinary & PLCC & 0.901 & 0.876 & 0.732 & 0.479 & 0.837 & 0.810 & 0.777 & 0.752 & 96.08 & ---\\
 & SRCC & 0.879 & 0.870 & 0.726 & 0.458 & 0.811 & 0.713 & 0.749 & 0.721 &  & \\
Rank 8, gain 1 & SRCC & 0.877 & 0.869 & 0.726 & 0.460 & 0.808 & 0.714 & 0.772 & 0.725 & 95.72 & ---\\
Rank 8, gain 4.47 & PLCC & 0.909 & 0.884 & 0.727 & 0.495 & 0.845 & 0.807 & 0.824 & 0.764 & 95.96 & ---\\
 & SRCC & 0.887 & 0.878 & 0.723 & 0.473 & 0.820 & 0.716 & 0.793 & 0.734 &  & \\
\midrule[.3pt]
\multicolumn{12}{@{}l}{\itshape MAE-L \quad {\scriptsize CVPR 2022 \citep{mae}}}\\
Intermediate & PLCC & 0.909 & 0.884 & 0.626 & 0.402 & 0.822 & 0.707 & 0.802 & 0.707 & --- & ---\\
 & SRCC & 0.887 & 0.879 & 0.586 & 0.398 & 0.783 & 0.623 & 0.781 & 0.675 &  & \\
Ordinary & PLCC & 0.886 & 0.873 & 0.608 & 0.421 & 0.787 & 0.683 & 0.739 & 0.685 & 48.52 & ---\\
 & SRCC & 0.860 & 0.868 & 0.555 & 0.419 & 0.754 & 0.595 & 0.691 & 0.647 &  & \\
\bottomrule\end{tabular*}

\vspace{-3pt}
\end{table}

Category accuracy depends on how the output is read (Table~\ref{tab:encoder-domains}). In CLIP-224, CIFAR-100 accuracy with the original text classifier falls from 78.01\% at the native output to 77.78\% with protection alone and 71.53\% after amplification. The corresponding figures for CLIP-336 are 77.21\%, 77.30\% and 75.85\%. A newly fitted ImageNet-100 probe changes less, with native-to-calibrated losses of 0.86 and 0.48 percentage points, respectively. The refitted probe measures category decodability. The original classifier tests alignment with CLIP text embeddings.

The table also includes the CLIP-336 variant with four additional chromatic directions and the intermediate and native MAE readouts \citep{mae}.

\section{Additional Results on Frozen Quality Cues}\label{app:full}
\begin{table}[htbp]
\centering\small
\caption{Three paths from the same fixed CLIP-336 state. Each path uses its own source-trained ridge predictor. The shortcut applies the ordinary final normalization and projection directly to the intermediate state.}
\label{tab:pathdomain}
\begin{tabular*}{\linewidth}{@{\extracolsep{\fill}}l!{\color{tabledivider}\vrule width 0.35pt}rr!{\color{tabledivider}\vrule width 0.35pt}rr!{\color{tabledivider}\vrule width 0.35pt}rr@{}}\toprule
 & \multicolumn{2}{c}{Intermediate} & \multicolumn{2}{c}{Shortcut through head} & \multicolumn{2}{c}{All blocks and head}\\
\cmidrule(lr){2-3}\cmidrule(lr){4-5}\cmidrule(lr){6-7}
Dataset & PLCC & SRCC & PLCC & SRCC & PLCC & SRCC\\
\midrule
KonIQ & 0.9395 & 0.9249 & 0.9361 & 0.9212 & 0.8871 & 0.8574\\
SPAQ & 0.8945 & 0.8924 & 0.8882 & 0.8857 & 0.8600 & 0.8509\\
KADID & 0.7414 & 0.7306 & 0.7356 & 0.7257 & 0.7314 & 0.7267\\
PIPAL & 0.5742 & 0.5547 & 0.5745 & 0.5552 & 0.4993 & 0.4723\\
LIVE-W & 0.8840 & 0.8571 & 0.8845 & 0.8559 & 0.8080 & 0.7746\\
AGIQA & 0.7885 & 0.6873 & 0.7732 & 0.6705 & 0.7954 & 0.6925\\
CSIQ & 0.8356 & 0.8012 & 0.8174 & 0.7869 & 0.7189 & 0.6974\\
\midrule
External mean & 0.7864 & 0.7539 & 0.7789 & 0.7467 & 0.7355 & 0.7024\\
\bottomrule\end{tabular*}

\end{table}
Mean external SRCC falls from 0.7539 at the intermediate state to 0.7024 at the final output (Table~\ref{tab:pathdomain}). CSIQ and PIPAL show substantial declines, whereas AGIQA improves slightly. The separately streamed intervention sweep has an intact external mean of 0.7034. Each intervention is compared with its intact endpoint from the same execution.

\subsection{Fixed-direction rankings and residual writes}\label{app:trace}
\begin{figure}[htbp]
\centering
\includegraphics{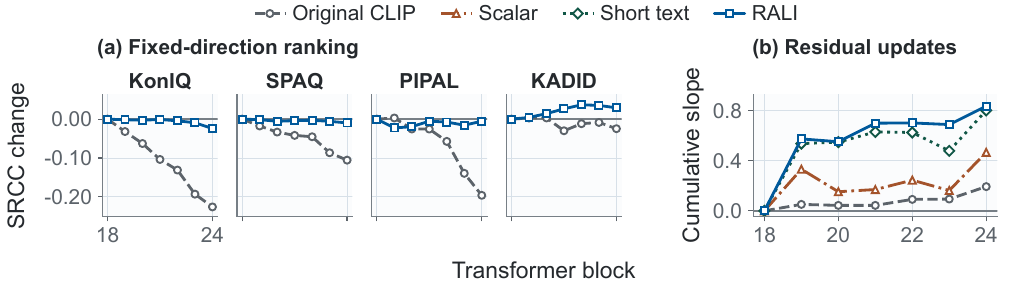}
\caption{Layerwise behavior of a fixed quality direction fitted at block~18 of frozen CLIP. (a) SRCC change relative to block~18 along the same unit direction $u$ before output normalization in intact CLIP and RALI across four datasets with recorded traces. (b) Cumulative slope $B_m$ regressing summed projected attention and MLP CLS updates downstream of block~18 on the original block-18 score on held-out KonIQ.}
\label{fig:quality-transmission}
\end{figure}

Complementing the counterfactual weight and activation interventions in Section~\ref{sec:mechanism}, we also trace a single source-fitted quality direction across blocks of the intact CLIP and RALI towers. We fit an affine ridge predictor of human opinion scores to the frozen CLIP ViT-L/14-336 class token after block~18 on the 7,046 KonIQ training images, and define its unit direction $u = w/\lVert w\rVert$. Holding $u$ fixed, we evaluate the scalar projection $u^\top h$ before output normalization across blocks~18--24 in both towers (Figure~\ref{fig:quality-transmission}a and Table~\ref{tab:axis-ranks}). The probe accesses source opinion scores only during the block-18 fit; the same unit vector defines all sixteen test correlations. Centering the projections adds a split-level constant and leaves rankings unchanged. By contrast, the path diagnostic in Table~\ref{tab:pathdomain} fits a new predictor at each path's endpoint.

On PIPAL, the frozen tower gives the stronger ranking at block~18 (0.5547 versus 0.4801), then drops to 0.3584 at block~24 while intact RALI retains 0.4747; similar declines occur on held-out KonIQ and SPAQ, whereas CLIP retains the higher final reading on KADID (Table~\ref{tab:axis-ranks}). To measure how downstream residual writes align with this pre-existing direction across checkpoints, let $\delta_j^m(x)$ denote checkpoint $m$'s CLS update in block $j \in \{19,\dots,24\}$ and let $s_0(x)$ be the centered block-18 projection of image $x$ in original CLIP. The regression slope of the summed projected writes on $s_0$ is
\begin{equation}
B_m=\frac{\operatorname{Cov}_x\!\left(s_0(x),
          \sum_{j=19}^{24} u^\top\delta_j^m(x)\right)}
         {\operatorname{Var}_x(s_0(x))}.
\label{eq:write}
\end{equation}
The direction $u$, reference scores $s_0$ and held-out KonIQ images are identical across checkpoints. Figure~\ref{fig:quality-transmission}b and Table~\ref{tab:writes} decompose $B_m$ into attention and MLP contributions across original CLIP, scalar fine-tuning, short-prompt fine-tuning and RALI. All three adapted towers raise the total slope relative to original CLIP (from 0.193 to 0.467, 0.801 and 0.836), though via different sublayer balances: scalar tuning lowers the attention slope (0.257 to 0.136) while flipping the MLP slope from $-0.064$ to $+0.330$, whereas short-prompt tuning and RALI increase both components. Because these traces measure intact towers along one fixed axis, they are descriptive rather than causal and should be read alongside the counterfactual late-block reversion in Section~\ref{sec:handoff}.

\begin{table}[htbp]
\centering\small
\caption{SRCC against human opinion along the fixed block-18 CLIP direction $u$. The four rows are all splits with recorded traces for both intact towers. The final column pair reads CLS before the output head.}
\label{tab:axis-ranks}
\begin{tabular}{@{}l!{\color{tabledivider}\vrule width 0.35pt}rr!{\color{tabledivider}\vrule width 0.35pt}rr@{}}\toprule
& \multicolumn{2}{c}{Reference state} & \multicolumn{2}{c}{Final block}\\
\cmidrule(lr){2-3}\cmidrule(lr){4-5}
Dataset & Original & RALI & Original & RALI\\\midrule
KonIQ & 0.9249 & 0.8983 & 0.6988 & 0.8742\\
SPAQ & 0.8924 & 0.8749 & 0.7868 & 0.8652\\
PIPAL & 0.5547 & 0.4801 & 0.3584 & 0.4747\\
KADID & 0.7306 & 0.6528 & 0.7060 & 0.6819\\
\bottomrule\end{tabular}

\end{table}

\begin{table}[htbp]
\centering\small
\caption{Regression slopes $B_m$ on held-out KonIQ and six-domain quality rankings. Totals use unrounded component slopes. The separate output probe fits a KonIQ ridge readout on each tower's projected output.}
\label{tab:writes}
\begin{tabular}{@{}l!{\color{tabledivider}\vrule width 0.35pt}rrr!{\color{tabledivider}\vrule width 0.35pt}r@{}}\toprule
Vision tower & Attention & MLP & Total & External SRCC\\\midrule
Original & $0.257$ & $-0.064$ & $0.193$ & 0.7034\\
Scalar & $0.136$ & $0.330$ & $0.467$ & 0.7566\\
Short text & $0.429$ & $0.373$ & $0.801$ & 0.7521\\
RALI & $0.574$ & $0.262$ & $0.836$ & 0.7405\\
\bottomrule\end{tabular}

\end{table}

\subsection{Directional transmission across encoders}\label{app:diagnostic}
For a fitted intermediate direction $u$, center intermediate and final pre-readout features and project each onto $u$, giving scalars $s$ and $t$. Regress $t$ on $s$ with slope $\alpha$ and define $R$ as the residual standard deviation divided by $|\alpha|\operatorname{sd}(s)$, with a numerical floor. Let $\kappa$ be the ratio of mean terminal to intermediate feature norm and $\eta$ the response of the terminal head along $u$. For CLIP the response uses $\|Wu\|/\|W\|_{\mathrm{op}}$ for projection $W$. DINOv2 and MAE use a relative LayerNorm scale and SigLIP uses the response of its pooling head to directional and random perturbations. These definitions follow each head's computation.

\begin{figure}[htbp]
\centering
\includegraphics{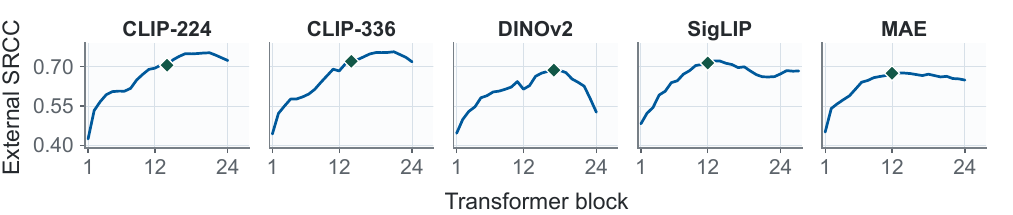}
\caption{Per-block quality readout in five frozen encoder configurations. Curves show mean SRCC across six external datasets for probes fitted separately at each block on KonIQ. Diamonds mark the blocks selected on KonIQ training folds. All curves use the same scales and end before the output head.}\label{fig:depth}
\end{figure}

The implemented summary is $\rho=|\alpha|\eta/(\kappa\sqrt{1+R^2})$. Across the five configurations, the correlation of $\log\rho$ with the final-minus-intermediate change in external SRCC is 0.932. Leaving out one configuration at a time gives values from 0.788 to 0.992. This is a descriptive fit to five points, including two CLIP settings. Figure~\ref{fig:depth} shows how quality readout varies across the measured blocks.

Normalization gives one concrete example of a readout's directional selectivity. Let $C=I-\mathbf{1}\mathbf{1}^\top/d$, $v=Ch$ and $\sigma=(\|v\|^2/d+\epsilon)^{1/2}$. Layer normalization with affine scale $\gamma$ maps a perturbation $a$ to the first-order response
\[
D\mathrm{LN}_h[a]=\frac{\operatorname{diag}(\gamma)}{\sigma}
\left(Ca-\frac{v\,v^\top a}{d\sigma^2}\right).
\]
A shift shared across all feature channels is removed exactly. A centered perturbation orthogonal to $v$ is scaled by $\operatorname{diag}(\gamma)/\sigma$. Whether an image-space brightness or color change induces such a hidden displacement depends on the visual encoder.

\section{Checkpoint, Module and Token Interventions}\label{app:checkpoint}
\subsection{Output geometry and scoring heads}
On held-out KonIQ, the absolute correlation of the leading principal component with human opinion rises from 0.086 in original CLIP to 0.869 in RALI. Each component is fitted in its own output space. This measures where quality lies in the variance spectrum, complementing the fixed-direction trace in Figure~\ref{fig:quality-transmission}.

The CLIP--RALI checkpoint audit measures a relative Frobenius change of 0.72\% in the visual backbone. A small weight displacement can accompany a large change in the geometry used by a readout. On KonIQ, the effective rank of the final representation drops from 227.9 to 124.7. In the short-prompt and scalar controls the corresponding values are 104.4 and 23.4, from a base value of 228.0 in the matched run. Effective rank is the exponential of the entropy of the normalized covariance spectrum. It describes the concentration of variance, while the quality correlation of each principal component identifies what the main axes predict.

We also evaluate changes to the score at the same final interface (Table~\ref{tab:headswap}). With the RALI tower fixed, replacing the released prototypes with the initial prototypes lowers external PLCC from 0.7837 to 0.7240 and SRCC from 0.7549 to 0.6989. Orthogonal Procrustes alignment on original features gives 0.6903 external SRCC. The prototype comparison on original features uses prototypes fitted in that feature space. The reference RALI scorer uses its own features and prototypes.
\begin{table}[!htbp]
\vspace{-4pt}
\centering\small\setlength{\tabcolsep}{2.5pt}
\caption{Prototype scorers on CLIP (ICML 2021) \citep{clip} and RALI (ICLR 2026) \citep{rali}. Each pair gives logistic-calibrated PLCC and SRCC. Ext.\ mean averages the six datasets outside KonIQ.}\label{tab:headswap}
\begin{tabular*}{\linewidth}{@{\extracolsep{\fill}}ll!{\color{tabledivider}\vrule width 0.35pt}*{7}{r}!{\color{tabledivider}\vrule width 0.35pt}r@{}}\toprule
Features and prototypes & Metric & KonIQ & SPAQ & KADID & PIPAL & LIVE-W & AGIQA & CSIQ & Ext. mean\\
\midrule
RALI, released prototypes & PLCC & 0.9368 & 0.8983 & 0.7369 & 0.5414 & 0.8973 & 0.7846 & 0.8437 & 0.7837\\
 & SRCC & 0.9173 & 0.8978 & 0.7247 & 0.5280 & 0.8756 & 0.7149 & 0.7882 & 0.7549\\
\addlinespace[2pt]
RALI, initial prototypes & PLCC & 0.8937 & 0.8797 & 0.6845 & 0.4301 & 0.8440 & 0.7743 & 0.7315 & 0.7240\\
 & SRCC & 0.8700 & 0.8758 & 0.6708 & 0.4289 & 0.8191 & 0.7120 & 0.6871 & 0.6989\\
\addlinespace[2pt]
CLIP, refitted prototypes & PLCC & 0.8918 & 0.8613 & 0.7509 & 0.5160 & 0.8304 & 0.7968 & 0.7031 & 0.7431\\
 & SRCC & 0.8634 & 0.8541 & 0.7465 & 0.4797 & 0.7970 & 0.6914 & 0.6869 & 0.7093\\
\bottomrule\end{tabular*}

\vspace{-5pt}
\end{table}

\subsection{Weight transplants and activation replacement}
For forward weight patching, we take selected visual tensors from RALI into the original CLIP. The readout transplant includes the final visual layer normalization and projection. For a reverse experiment we restore selected weights of RALI to their pretrained values. The PCA/prototype scoring rule stays fixed within each sweep. A module's isolated forward effect depends on the remaining network. For example, transferring the middle block group can improve external quality in a forward transplant, and restoring the same group can also improve external quality in the reverse experiment (Table~\ref{tab:patch}). These operations evaluate distinct hybrid networks.

\begin{table}[!htbp]
\centering\small\setlength{\tabcolsep}{4pt}
\caption{Selected visual weight transplants and reconstructions with the RALI scorer (ICLR 2026) \citep{rali}. PLCC uses logistic calibration. Raw is Pearson correlation on the original scores. External columns average the six dataset correlations.}\label{tab:patch}
\begin{tabular*}{\linewidth}{@{\extracolsep{\fill}}l!{\color{tabledivider}\vrule width 0.35pt}rrr!{\color{tabledivider}\vrule width 0.35pt}rrr@{}}\toprule
 & \multicolumn{3}{c}{KonIQ} & \multicolumn{3}{c}{Six external datasets}\\
\cmidrule(lr){2-4}\cmidrule(lr){5-7}
Intervention & PLCC & Raw & SRCC & PLCC & Raw & SRCC\\
\midrule
Readout only & 0.7056 & 0.6946 & 0.6635 & 0.7337 & 0.7218 & 0.6962\\
Readout and blocks 9--16 & 0.9040 & 0.8998 & 0.8728 & 0.7891 & 0.7800 & 0.7584\\
Restore blocks 9--16 in RALI & 0.8999 & 0.8960 & 0.8715 & 0.8103 & 0.7998 & 0.7806\\
Readout and all feed-forward layers & 0.9273 & 0.9260 & 0.9052 & 0.7962 & 0.7869 & 0.7665\\
Readout and all attention layers & 0.8672 & 0.8593 & 0.8307 & 0.7907 & 0.7806 & 0.7568\\
Readout and query/key projections & 0.7541 & 0.7418 & 0.7108 & 0.7513 & 0.7396 & 0.7140\\
Readout and value/output projections & 0.8407 & 0.8309 & 0.8004 & 0.7818 & 0.7723 & 0.7460\\
\midrule
Rank four reconstruction & 0.9234 & 0.9210 & 0.8972 & 0.7988 & 0.7892 & 0.7692\\
Rank eight reconstruction & 0.9288 & 0.9272 & 0.9040 & 0.7975 & 0.7884 & 0.7686\\
Full update at scale 0.6 & 0.9209 & 0.9187 & 0.8957 & 0.8036 & 0.7944 & 0.7745\\
Released RALI & 0.9368 & 0.9366 & 0.9173 & 0.7837 & 0.7748 & 0.7549\\
\bottomrule\end{tabular*}

\vspace{1pt}
\end{table}

Activation replacement keeps the recipient weights fixed. At each block in a selected window, we replace either the class-token row or all patch rows of the recipient output with the corresponding RALI activations for that image. The downstream recipient runs normally. On the screening set, replacing class rows across blocks 13--16 gives mean external SRCC 0.7757, compared with 0.7222 for patch rows over the same window. Across blocks 21--24 the corresponding values are 0.7542 and 0.7364. Screening uses the complete KonIQ validation set and up to 600 evenly spaced images per test split. The last window includes the class token immediately upstream of the scoring head.

A complementary experiment restores individual attention heads to their pretrained weights in the adapted model. The largest single-head drop on KonIQ validation among 384 heads is 0.0009. The correlation between the weight-change norm and that validation drop is 0.037. Several modules can therefore contribute to a useful composite state even when each single-head reversal has a small marginal effect.

A finer decomposition measures the contribution of each of the 24,576 downstream MLP units along the original quality direction on the KonIQ training images. Among the 500 units with the most negative original slopes, 57.0\% have a larger slope after RALI alignment. The comparison counts any increase in slope, including increases that stay below zero. The mean slope over these selected units changes from $-0.00115$ to $-0.00134$.

\subsection{Depth handoffs and per-dataset sublayer transplants}\label{app:handoffs}
Section~\ref{sec:handoff} summarizes weight-level depth handoffs and sublayer transplants before focusing on single-layer activation transfers. Table~\ref{tab:app-hybrids} reports the full seven-dataset breakdown across all 15,884 test images under the fixed RALI terminal normalization, visual projection, PCA transform and prototype scorer.

\begin{table}[!htbp]
\centering\footnotesize\setlength{\tabcolsep}{2.2pt}\renewcommand{\arraystretch}{1.04}
\caption{Per-dataset SRCC and six-external-dataset mean SRCC / raw PLCC for complementary depth handoffs and forward/reverse sublayer transplants between CLIP ViT-L/14-336 and RALI on all 15,884 test images under the fixed RALI readout and prototype scorer. Bold and underline mark the best and second-best values per column within each panel.}
\label{tab:app-hybrids}
\begin{tabular*}{\linewidth}{@{\extracolsep{\fill}}l!{\color{tabledivider}\vrule width 0.35pt}r!{\color{tabledivider}\vrule width 0.35pt}*{6}{r}!{\color{tabledivider}\vrule width 0.35pt}rr@{}}\toprule
 & & \multicolumn{6}{c}{External datasets (SRCC)} & \multicolumn{2}{c}{Ext.\ mean}\\
\cmidrule(lr){3-8}\cmidrule(lr){9-10}
Hybrid configuration & KonIQ & SPAQ & LIVE-W & KADID & CSIQ & PIPAL & AGIQA & SRCC & Raw PLCC\\\midrule
\multicolumn{10}{@{}l}{\textit{(a) Complementary depth handoffs (fixed RALI readout and scorer)}}\\
CLIP $+$ CLIP (readout only) & 0.6635 & 0.8255 & 0.6983 & 0.7477 & 0.7310 & 0.4502 & 0.7243 & 0.6962 & 0.7218\\
RALI 1--12 $+$ CLIP 13--24 & 0.8338 & 0.8760 & 0.8174 & 0.7401 & \textbf{0.8349} & \textbf{0.5708} & 0.7460 & \underline{0.7642} & \textbf{0.7858}\\
CLIP 1--12 $+$ RALI 13--24 & 0.8820 & 0.8830 & 0.8685 & \textbf{0.7697} & 0.7666 & 0.5054 & \underline{0.7514} & 0.7574 & 0.7750\\
RALI 1--18 $+$ CLIP 19--24 & \underline{0.9073} & \underline{0.8970} & \underline{0.8743} & 0.7380 & \underline{0.8152} & \underline{0.5498} & 0.7234 & \textbf{0.7663} & \underline{0.7854}\\
CLIP 1--18 $+$ RALI 19--24 & 0.7664 & 0.8528 & 0.7850 & \underline{0.7609} & 0.7692 & 0.4824 & \textbf{0.7548} & 0.7342 & 0.7568\\
RALI $+$ RALI (full) & \textbf{0.9174} & \textbf{0.8979} & \textbf{0.8756} & 0.7247 & 0.7880 & 0.5282 & 0.7147 & 0.7549 & 0.7749\\
\midrule[.3pt]
\multicolumn{10}{@{}l}{\textit{(b) Forward sublayer transplants into CLIP and reverse knockouts in RALI (fixed RALI readout and scorer)}}\\
All-24 MLP only & 0.9052 & 0.8962 & 0.8731 & 0.7367 & \underline{0.7994} & \underline{0.5569} & 0.7370 & 0.7665 & 0.7869\\
All-24 MLP reverted & 0.8280 & 0.8756 & 0.8240 & \textbf{0.7718} & 0.7990 & 0.5429 & \textbf{0.7509} & 0.7607 & 0.7841\\
All-24 Attention only & 0.8307 & 0.8744 & 0.8244 & \underline{0.7628} & 0.7943 & 0.5372 & \underline{0.7476} & 0.7568 & 0.7806\\
All-24 Attention reverted & 0.9050 & 0.8974 & \underline{0.8765} & 0.7428 & \textbf{0.8029} & \textbf{0.5627} & 0.7421 & \textbf{0.7707} & \textbf{0.7907}\\
All-24 Attention V/O only & 0.8004 & 0.8654 & 0.7985 & 0.7550 & 0.7850 & 0.5275 & 0.7445 & 0.7460 & 0.7723\\
All-24 Attention V/O reverted & \underline{0.9101} & \textbf{0.8992} & \textbf{0.8796} & 0.7392 & 0.7980 & 0.5544 & 0.7352 & \underline{0.7676} & \underline{0.7872}\\
All-24 Attention Q/K only & 0.7108 & 0.8398 & 0.7317 & 0.7588 & 0.7528 & 0.4666 & 0.7340 & 0.7140 & 0.7396\\
All-24 Attention Q/K reverted & \textbf{0.9160} & \underline{0.8975} & 0.8755 & 0.7288 & 0.7941 & 0.5376 & 0.7221 & 0.7593 & 0.7795\\
\bottomrule\end{tabular*}

\vspace{3pt}
\end{table}

Splitting the 24 visual blocks at block~12 yields two complementary halves that both outperform full RALI (0.7549 external SRCC, 0.7749 raw PLCC): adapting only the first 12 blocks (RALI 1--12 $+$ CLIP 13--24) reaches 0.7642 external SRCC (0.7858 raw PLCC), while adapting only the last 12 blocks (CLIP 1--12 $+$ RALI 13--24) reaches 0.7574 (0.7750). Their per-dataset profiles diverge sharply. Keeping late blocks frozen yields large advantages on restored PIPAL images (0.5708 versus 0.5054) and synthetic CSIQ distortions (0.8349 versus 0.7666), whereas adapting the second half favors authentic LIVE Challenge photographs (0.8685 versus 0.8174) and KADID (0.7697 versus 0.7401). Comparable macro averages therefore mask distinct domain specializations rather than identical computations.

Testing the boundary at block~18 directly probes the late-block narrative in Appendix~\ref{app:trace}. Reverting RALI's final six blocks back to frozen CLIP (RALI 1--18 $+$ CLIP 19--24) lowers held-out KonIQ slightly from 0.9174 to 0.9073 while raising six-domain external SRCC from 0.7549 to 0.7663 (raw PLCC 0.7749 to 0.7854), with gains across KADID, CSIQ, PIPAL and AGIQA. Conversely, installing only those six adapted blocks into CLIP (CLIP 1--18 $+$ RALI 19--24) also improves CLIP substantially (0.6962 to 0.7342 external SRCC). Both directional weight tests hold simultaneously, showing that intact-tower fixed-direction traces do not determine counterfactual hybrid outcomes once frozen late blocks receive an already-adapted intermediate state.

Panel~(b) decomposes adapted weights by sublayer across all 24 blocks. In forward transplants into CLIP, feed-forward MLP weights alone recover 0.9052 on KonIQ and reach 0.7665 external SRCC (0.7869 raw PLCC), outperforming full RALI externally. Attention updates alone reach 0.7568 external SRCC; separating attention into equal-parameter subsets confirms that value/output projections (0.7460 external SRCC, 0.8004 KonIQ) drive far more of the gain than query/key routing projections (0.7140 external SRCC, 0.7108 KonIQ). Mirroring the window reversal in Section~\ref{sec:reversal}, reverting any single sublayer family back to frozen CLIP inside full RALI also raises external mean SRCC above 0.7549—peaking at 0.7707 (0.7907 raw PLCC) when all attention weights are reverted while MLP updates remain.

\subsection{Weight compression and feature-space protection}
Truncating each eligible RALI weight update to rank eight gives an external SRCC of 0.7686, compared with 0.7549 for the released scorer, with lower held-out source correlation. The top eight singular components carry about 28\% of update energy on average across eligible matrices. With the scalar-trained model, keeping the first eight components likewise gives external SRCC 0.7704, compared with 0.7569 for the full reconstructed matrix updates. These are post-training reconstructions. The singular spaces belong to the weight matrices. The protected basis in Equation~\ref{eq:protect} is fitted in activation space on the original encoder.

As a further check, we compare the mean absolute similarity of the leading feature axes to quality and semantic text descriptors. On KonIQ the quality-minus-semantic difference is $-0.0047$ for original features, $0.0143$ after rank-eight reconstruction, and $0.0157$ for full RALI. On PIPAL the respective values are $-0.0040$, $0.0112$, and $0.0137$. The compressed update retains much of the output geometry measured by this particular vocabulary.

\section{Responses to Image Distortions}\label{app:distortions}
Filtering the same images before scoring tests how an adapted readout uses spatial frequency. On KonIQ, retaining only very low frequencies (normalized radius at most 0.05) gives an original-model SRCC of 0.338 and a RALI SRCC of $-0.217$ against the original opinion scores. Under high-pass filtering at radius 0.80 the values are $-0.125$ and 0.234. These tests measure the stability of the scoring rule under image perturbation. The labels still describe the original images.

Within a named distortion, the comparison instead uses the human scores of the actual distorted images. Table~\ref{tab:distort} shows both directions of change. For each distortion we use all available KADID examples of that type in the checkpoint diagnostic. In a separate spatial diagnostic, mean final-six-block class-attention entropy on KonIQ rises from 0.662 to 0.694 after alignment. Attention spread and frequency sensitivity characterize behavior of the checkpoint; causal localization uses the separate interventions in Appendix~\ref{app:checkpoint}.
\begin{table}[htbp]
\vspace{-5pt}
\centering\small
\caption{Within-distortion ranking on KADID. The same original images and distortions are scored by CLIP (ICML 2021) \citep{clip} and RALI (ICLR 2026) \citep{rali}. Results use the full distortion-specific subset.}\label{tab:distort}
\begin{tabular}{@{}l!{\color{tabledivider}\vrule width 0.35pt}rr!{\color{tabledivider}\vrule width 0.35pt}l!{\color{tabledivider}\vrule width 0.35pt}rr@{}}\toprule
Distortion & Original & RALI & Distortion & Original & RALI\\\midrule
Gaussian blur & 0.8884 & 0.9349 & Color shift & 0.6048 & 0.2192\\
Lens blur & 0.7692 & 0.9088 & Saturation change (type 1) & 0.5101 & 0.3558\\
JPEG2000 & 0.7784 & 0.9194 & Mean shift & 0.2518 & 0.3647\\
Impulse noise & 0.6747 & 0.8325 & Non-eccentricity patch & 0.4967 & 0.4034\\
\bottomrule\end{tabular}
\vspace{-5pt}
\end{table}

\section{Frozen-Encoder Ablations}\label{app:sweeps}
The CLIP-336 sweep fixes the reference at block 18, the state used to trace quality across checkpoints. Table~\ref{tab:anchor} varies rank, output gain and global damping from that same state. The largest observed seven-dataset mean SRCC in the sweep is 0.782 at rank eight and gain four. Selecting this row by its evaluation mean uses the outcomes on those seven datasets. The cross-encoder row in Table~\ref{tab:koniq-bench} selects block 14 by KonIQ training-fold validation and computes a gain of six, yielding 0.770 on the same datasets. Both the reference and the gain differ between these runs.

\begin{table}[!ht]
\centering\small\setlength{\tabcolsep}{3pt}
\caption{CLIP-336 ablations from the fixed block-18 state. Each intervention reports SRCC. The native and rank-eight, gain-four rows also report calibrated PLCC. Cat.\ gives CIFAR-100 zero-shot top-1 accuracy with the original text classifier. Global scaling acts on every downstream class-token update.}
\label{tab:anchor}
\begin{tabular*}{\linewidth}{@{\extracolsep{\fill}}lrl!{\color{tabledivider}\vrule width 0.35pt}*{7}{r}!{\color{tabledivider}\vrule width 0.35pt}r@{}}\toprule
Intervention & Cat. (\%) & Metric & KonIQ & SPAQ & KADID & PIPAL & LIVE-W & AGIQA & CSIQ & Mean\\
\midrule
Native output & 77.24 & PLCC & 0.887 & 0.860 & 0.730 & 0.502 & 0.809 & 0.795 & 0.724 & 0.758\\
 &  & SRCC & 0.857 & 0.851 & 0.726 & 0.474 & 0.776 & 0.692 & 0.702 & 0.725\\
\addlinespace[2pt]
Scale all updates by 0.25 & 61.99 & SRCC & 0.905 & 0.888 & 0.754 & 0.561 & 0.853 & 0.694 & 0.802 & \underline{0.780}\\
\addlinespace[2pt]
Rank 1, gain 1 & 77.20 & SRCC & 0.890 & 0.877 & 0.745 & 0.510 & 0.806 & 0.688 & 0.746 & 0.752\\
\addlinespace[2pt]
Rank 8, gain 1 & 77.46 & SRCC & 0.893 & 0.882 & 0.744 & 0.508 & 0.817 & 0.694 & 0.758 & 0.757\\
\addlinespace[2pt]
Rank 8, gain 2 & 77.35 & SRCC & 0.910 & 0.889 & 0.743 & 0.533 & 0.834 & 0.689 & 0.787 & 0.769\\
\addlinespace[2pt]
Rank 8, gain 4 & 76.48 & PLCC & 0.934 & 0.895 & 0.765 & 0.585 & 0.880 & 0.791 & 0.839 & 0.813\\
 &  & SRCC & 0.917 & 0.892 & 0.757 & 0.559 & 0.852 & 0.694 & 0.805 & \textbf{0.782}\\
\addlinespace[2pt]
Rank 32, gain 4 & 72.90 & SRCC & 0.918 & 0.891 & 0.738 & 0.558 & 0.849 & 0.682 & 0.807 & 0.778\\
\bottomrule\end{tabular*}

\end{table}

At that fixed reference, protecting one direction raises mean SRCC from 0.725 to 0.752 and changes zero-shot accuracy by 0.04 percentage points. Amplifying eight protected directions by four raises the mean from 0.757 to 0.782 and reduces category accuracy from 77.46\% to 76.48\%. Increasing the rank to 32 at the same gain lowers both measures. Table~\ref{tab:controls} reports external SRCC and recognition at all three measured gains for ranks 8 and 32, alongside neuron suppression, larger subspaces and global attenuation. Each variant fits its own quality readout on the same source data.
\begin{table}[!ht]
\centering\small
\caption{CLIP-336 intervention sweep from the fixed block-18 state. External is mean SRCC on the six external datasets. Category is CIFAR-100 zero-shot top-1 accuracy.}\label{tab:controls}
\begin{tabular}{@{}l!{\color{tabledivider}\vrule width 0.35pt}rr!{\color{tabledivider}\vrule width 0.35pt}r@{}}\toprule
Intervention & KonIQ & External & Category (\%)\\\midrule
Intact & 0.8574 & 0.7034 & 77.24\\
Suppress 256 neurons & 0.8605 & 0.7092 & 76.86\\
Suppress 1,024 neurons & 0.8631 & 0.7137 & 76.88\\
Suppress 3,072 neurons & 0.8692 & 0.7136 & 76.87\\
\midrule
Protect rank 1, unit gain & 0.8901 & 0.7286 & 77.20\\
Protect rank 8, unit gain & 0.8929 & 0.7339 & 77.46\\
Protect rank 32, unit gain & 0.8968 & 0.7283 & 75.54\\
Protect rank 64, unit gain & 0.8982 & 0.7346 & 75.17\\
Protect rank 8, gain two & 0.9099 & 0.7457 & 77.35\\
Protect rank 8, gain four & 0.9172 & 0.7599 & 76.48\\
Protect rank 32, gain two & 0.9119 & 0.7405 & 75.30\\
Protect rank 32, gain four & 0.9181 & 0.7542 & 72.90\\
\midrule
Global scale 0 & 0.9211 & 0.7466 & 2.18\\
Global scale 0.25 & 0.9054 & 0.7586 & 61.99\\
Global scale 0.50 & 0.8911 & 0.7442 & 74.92\\
\bottomrule\end{tabular}
\end{table}
\begin{samepage}
Multiplying the entire downstream class-token update by 0.25 gives 0.780 mean SRCC, close to selective rank-eight protection at 0.782. The original category classifier separates the two, with 61.99\% accuracy under global attenuation and 76.48\% under selective protection. At zero global scale, the full reference token bypasses every later class-token update and category accuracy falls to 2.18\%.
\par\end{samepage}

\clearpage
\section{Multimodal Scoring and Interface Controls}\label{app:multi}
\subsection{Matched KonIQ Qwen2.5-VL configurations and parameter budgets}\label{app:qwen-sources}
For every adapted linear layer in Qwen2.5-VL-7B, FP32 LoRA adds $(\alpha/r)BA\,\mathrm{Dropout}(x)$ to the frozen output, with $A\in\mathbb{R}^{r\times d_{\rm in}}$ initialized via Kaiming uniform, $B\in\mathbb{R}^{d_{\rm out}\times r}$ initialized to zero, $\alpha=2r$, and a configured dropout probability of 0.05. During optimization, decoder LoRA uses dropout. The vision tower and merger remain in evaluation mode, which disables dropout in their LoRA modules while allowing gradients to update the adapters. Every matched run pairs each sampled KonIQ image with a random second KonIQ image, selects the evaluation prompt (\emph{What is your quality rating for this image?}) with probability 0.30 and otherwise draws uniformly from ten prompts, and verifies zero drift across all 8.29B pretrained base weights.

Table~\ref{tab:qwen-params} itemizes the exact visual, merger, suite and decoder weights for all matched configurations. Alongside the two main budgets, we include a frozen-shallow ablation of token relay (\emph{Token relay (frz.\ L1--12)}, 5.89M) that freezes blocks 1--12, restricts LoRA to blocks 13--32 ($r=8$), taps three peak blocks $\{14,16,18\}$ into the post-\texttt{ln\_q} space only, reads 42-dimensional internal pre-RMSNorm moments without opponent chrominance statistics, and uses the raw linear cosine anchor $0.12\,d(v,v_0)+0.03\,d(a,a_0)$.

\paragraph{Pairwise objective.}
We use a fixed-variance variant of the DeQA fidelity loss \citep{deqa}. Let $y_i$ and $\sigma_i$ be the normalized mean and standard deviation of the human ratings for image $i$. In Equation~\ref{eq:anchor}, $p_i$ is the normalized target distribution over five quality levels and $\widehat p_i$ is the softmax over the corresponding rating words, from \emph{bad} (1) to \emph{excellent} (5). With $\Phi$ denoting the standard normal cumulative distribution function, the target and predicted probabilities that image $i$ outranks image $j$ are
\[
q_{ij}=\Phi\!\left(\frac{y_i-y_j}{\sqrt{\sigma_i^2+\sigma_j^2+\epsilon}}\right),\qquad
\widehat q_{ij}=\Phi\!\left(\frac{\hat s_i-\hat s_j}{\sqrt{2}}\right).
\]
The predicted probability uses unit variance per image. We average $1-\sqrt{q_{ij}\widehat q_{ij}+\epsilon}-\sqrt{(1-q_{ij})(1-\widehat q_{ij})+\epsilon}$ over the sampled pairs, with $\epsilon=10^{-8}$.

\begin{table}[!htbp]
\centering\small\setlength{\tabcolsep}{2.5pt}
\caption{Exact trainable parameter counts and peak VRAM across matched KonIQ Qwen2.5-VL-7B configurations. All runs keep the 8.29B base model frozen with zero weight drift.}
\label{tab:qwen-params}
\begin{tabular*}{\linewidth}{@{\extracolsep{\fill}}l!{\color{tabledivider}\vrule width 0.35pt}rrrr!{\color{tabledivider}\vrule width 0.35pt}rr@{}}\toprule
Configuration & ViT LoRA & Merger LoRA & Relay / Suite & Vis+Mrg & LLM LoRA & Peak VRAM\\
\midrule
LoRA (6M) & 5,575,680 & 303,104 & 0 & 5,878,784 & 80,740,352 & 26.6\,GB\\
LoRA + anchor (6M) & 5,575,680 & 303,104 & 0 & 5,878,784 & 80,740,352 & 26.7\,GB\\
Token relay (frz.\ L1--12) & 3,484,800 & 606,208 & 1,800,448 & 5,891,456 & 80,740,352 & 26.9\,GB\\
Token relay (6M) & 4,530,240 & 303,104 & 1,037,924 & 5,871,268 & 80,740,352 & 28.3\,GB\\
\midrule[.3pt]
LoRA (15M) & 13,939,200 & 909,312 & 0 & 14,848,512 & 80,740,352 & 26.7\,GB\\
Token relay (15M) & 11,848,320 & 606,208 & 2,323,268 & 14,777,796 & 80,740,352 & 28.4\,GB\\
Spatial relay (15M) & 3,932,160 & 606,208 & 10,254,112 & 14,792,480 & 80,740,352 & 29.0\,GB\\
\bottomrule\end{tabular*}

\end{table}

\subsection{Complete epoch-three and epoch-four quality benchmarks}
Table~\ref{tab:qwen-epochs} reports both epoch-three and epoch-four checkpoints across all seven datasets, together with held-out KonIQ MAE and mean four-dataset uncertainty rank correlation (Std SRCC across KonIQ, SPAQ, LIVE Challenge and KADID). Moving from epoch three to epoch four slightly lowers external SRCC for both token relays ($-0.0033$ at 6M, $-0.0037$ at 15M) while keeping spatial relay flat ($0.7351$ to $0.7353$). Relative to plain LoRA at epoch four, Token relay differs by $-0.0030$ at 6M and $-0.0029$ at 15M in mean external SRCC.

\begin{table}[!htbp]
\centering\scriptsize\setlength{\tabcolsep}{1.2pt}
\caption{Epoch-three and epoch-four checkpoints for all matched KonIQ Qwen2.5-VL-7B runs (PLCC/SRCC across 15,884 test images). Lower MAE on held-out KonIQ is better. Std averages uncertainty SRCC across KonIQ, SPAQ, LIVE Challenge and KADID.}
\label{tab:qwen-epochs}
\begin{tabular*}{\linewidth}{@{\extracolsep{\fill}}lc!{\color{tabledivider}\vrule width 0.35pt}*{7}{c}!{\color{tabledivider}\vrule width 0.35pt}cc!{\color{tabledivider}\vrule width 0.35pt}rr@{}}\toprule
Model & Ep. & KonIQ & SPAQ & KADID & PIPAL & LIVE-W & AGIQA & CSIQ & Ext.\ 6 & Mean & MAE & Std\\
\midrule
Base & --- & .701\textcolor{cuegray}{/}.617 & .856\textcolor{cuegray}{/}.857 & .544\textcolor{cuegray}{/}.480 & .424\textcolor{cuegray}{/}.431 & .782\textcolor{cuegray}{/}.732 & .812\textcolor{cuegray}{/}.749 & .685\textcolor{cuegray}{/}.574 & .684\textcolor{cuegray}{/}.637 & .686\textcolor{cuegray}{/}.634 & .414 & .117\\
\midrule[.3pt]
LoRA (6M) & 3 & .955\textcolor{cuegray}{/}.944 & .899\textcolor{cuegray}{/}.901 & .669\textcolor{cuegray}{/}.663 & .505\textcolor{cuegray}{/}.491 & .895\textcolor{cuegray}{/}.868 & .796\textcolor{cuegray}{/}.751 & .711\textcolor{cuegray}{/}.671 & .746\textcolor{cuegray}{/}.724 & .776\textcolor{cuegray}{/}.756 & .172 & .339\\
 & 4 & .956\textcolor{cuegray}{/}.944 & .900\textcolor{cuegray}{/}.901 & .667\textcolor{cuegray}{/}.661 & .509\textcolor{cuegray}{/}.493 & .894\textcolor{cuegray}{/}.867 & .796\textcolor{cuegray}{/}.752 & .711\textcolor{cuegray}{/}.673 & .746\textcolor{cuegray}{/}.724 & .776\textcolor{cuegray}{/}.756 & .172 & .338\\
LoRA + anchor (6M) & 3 & .951\textcolor{cuegray}{/}.939 & .899\textcolor{cuegray}{/}.900 & .664\textcolor{cuegray}{/}.661 & .504\textcolor{cuegray}{/}.490 & .881\textcolor{cuegray}{/}.849 & .797\textcolor{cuegray}{/}.752 & .691\textcolor{cuegray}{/}.636 & .739\textcolor{cuegray}{/}.715 & .770\textcolor{cuegray}{/}.747 & .178 & .326\\
 & 4 & .950\textcolor{cuegray}{/}.937 & .899\textcolor{cuegray}{/}.899 & .658\textcolor{cuegray}{/}.654 & .505\textcolor{cuegray}{/}.490 & .881\textcolor{cuegray}{/}.848 & .800\textcolor{cuegray}{/}.755 & .690\textcolor{cuegray}{/}.639 & .739\textcolor{cuegray}{/}.714 & .769\textcolor{cuegray}{/}.746 & .179 & .324\\
Token relay (frz.\ L1--12) & 3 & .946\textcolor{cuegray}{/}.932 & .899\textcolor{cuegray}{/}.899 & .665\textcolor{cuegray}{/}.657 & .527\textcolor{cuegray}{/}.507 & .875\textcolor{cuegray}{/}.841 & .805\textcolor{cuegray}{/}.744 & .735\textcolor{cuegray}{/}.678 & .751\textcolor{cuegray}{/}.721 & .779\textcolor{cuegray}{/}.751 & .183 & .300\\
 & 4 & .946\textcolor{cuegray}{/}.932 & .899\textcolor{cuegray}{/}.899 & .662\textcolor{cuegray}{/}.653 & .528\textcolor{cuegray}{/}.506 & .876\textcolor{cuegray}{/}.843 & .805\textcolor{cuegray}{/}.744 & .729\textcolor{cuegray}{/}.671 & .750\textcolor{cuegray}{/}.719 & .778\textcolor{cuegray}{/}.750 & .180 & .297\\
Token relay (6M) & 3 & .952\textcolor{cuegray}{/}.939 & .900\textcolor{cuegray}{/}.900 & .673\textcolor{cuegray}{/}.670 & .516\textcolor{cuegray}{/}.497 & .885\textcolor{cuegray}{/}.857 & .809\textcolor{cuegray}{/}.743 & .733\textcolor{cuegray}{/}.682 & .753\textcolor{cuegray}{/}.725 & .781\textcolor{cuegray}{/}.755 & .173 & .316\\
 & 4 & .952\textcolor{cuegray}{/}.939 & .900\textcolor{cuegray}{/}.900 & .667\textcolor{cuegray}{/}.664 & .514\textcolor{cuegray}{/}.494 & .884\textcolor{cuegray}{/}.856 & .805\textcolor{cuegray}{/}.741 & .726\textcolor{cuegray}{/}.675 & .750\textcolor{cuegray}{/}.721 & .778\textcolor{cuegray}{/}.753 & .173 & .316\\
\midrule[.3pt]
LoRA (15M) & 3 & .956\textcolor{cuegray}{/}.944 & .898\textcolor{cuegray}{/}.899 & .669\textcolor{cuegray}{/}.662 & .503\textcolor{cuegray}{/}.483 & .895\textcolor{cuegray}{/}.867 & .804\textcolor{cuegray}{/}.755 & .721\textcolor{cuegray}{/}.677 & .748\textcolor{cuegray}{/}.724 & .778\textcolor{cuegray}{/}.755 & .168 & .319\\
 & 4 & .956\textcolor{cuegray}{/}.945 & .898\textcolor{cuegray}{/}.899 & .669\textcolor{cuegray}{/}.663 & .507\textcolor{cuegray}{/}.483 & .895\textcolor{cuegray}{/}.868 & .802\textcolor{cuegray}{/}.755 & .721\textcolor{cuegray}{/}.681 & .749\textcolor{cuegray}{/}.725 & .778\textcolor{cuegray}{/}.756 & .168 & .316\\
Token relay (15M) & 3 & .956\textcolor{cuegray}{/}.942 & .899\textcolor{cuegray}{/}.899 & .674\textcolor{cuegray}{/}.670 & .524\textcolor{cuegray}{/}.501 & .891\textcolor{cuegray}{/}.865 & .804\textcolor{cuegray}{/}.744 & .716\textcolor{cuegray}{/}.674 & .751\textcolor{cuegray}{/}.726 & .781\textcolor{cuegray}{/}.757 & .167 & .325\\
 & 4 & .955\textcolor{cuegray}{/}.942 & .899\textcolor{cuegray}{/}.900 & .666\textcolor{cuegray}{/}.661 & .525\textcolor{cuegray}{/}.500 & .890\textcolor{cuegray}{/}.865 & .802\textcolor{cuegray}{/}.744 & .706\textcolor{cuegray}{/}.663 & .748\textcolor{cuegray}{/}.722 & .778\textcolor{cuegray}{/}.754 & .169 & .327\\
Spatial relay (15M) & 3 & .956\textcolor{cuegray}{/}.944 & .901\textcolor{cuegray}{/}.902 & .685\textcolor{cuegray}{/}.681 & .455\textcolor{cuegray}{/}.449 & .894\textcolor{cuegray}{/}.868 & .815\textcolor{cuegray}{/}.750 & .796\textcolor{cuegray}{/}.761 & .758\textcolor{cuegray}{/}.735 & .786\textcolor{cuegray}{/}.765 & .163 & .327\\
 & 4 & .956\textcolor{cuegray}{/}.944 & .902\textcolor{cuegray}{/}.902 & .683\textcolor{cuegray}{/}.677 & .460\textcolor{cuegray}{/}.454 & .895\textcolor{cuegray}{/}.871 & .811\textcolor{cuegray}{/}.748 & .797\textcolor{cuegray}{/}.760 & .758\textcolor{cuegray}{/}.735 & .786\textcolor{cuegray}{/}.765 & .164 & .329\\
\bottomrule\end{tabular*}

\end{table}

\subsection{Paired bootstrap significance and ablation analysis}
Table~\ref{tab:qwen-bootstrap} gives paired 95\% image-bootstrap intervals ($B=1{,}000$) for key pairwise comparisons. At epoch three, upgrading the frozen-L1--12, raw-cosine ablation to full Token relay (6M) improves external SRCC by $+0.0038$ ($[+0.0005,+0.0070]$) and seven-dataset SRCC by $+0.0044$ ($[+0.0015,+0.0073]$), raises KADID color shift from 0.266 to 0.392, and lifts four-choice noise identification from 59.0\% to 69.0\%. Against anchored LoRA at equal budget, Token relay (6M) gains $+0.0073$ external SRCC ($[+0.0037,+0.0108]$) and $+0.0360$ on CSIQ at epoch four. At epoch three and the 15M budget, Spatial relay exceeds LoRA (15M) by $+0.0112$ external SRCC ($[+0.0065,+0.0156]$), while Token relay (15M) beats LoRA (15M) by $+0.0181$ on PIPAL ($[+0.0110,+0.0254]$) and beats Spatial relay by $+0.0520$ on PIPAL ($[+0.0387,+0.0645]$).

\begin{table}[!htbp]
\centering\scriptsize\setlength{\tabcolsep}{1.8pt}
\caption{Paired image-bootstrap SRCC differences ($B=1{,}000$) between matched KonIQ Qwen2.5-VL-7B checkpoints.}
\label{tab:qwen-bootstrap}
\resizebox{\linewidth}{!}{\begin{tabular}{@{}l!{\color{tabledivider}\vrule width 0.35pt}cccc@{}}\toprule
Comparison (A minus B) & Ext.\ 6 SRCC ($\Delta$, 95\% CI) & Mean 7 SRCC ($\Delta$, 95\% CI) & PIPAL SRCC ($\Delta$, 95\% CI) & CSIQ SRCC ($\Delta$, 95\% CI)\\
\midrule
Spatial (15M) $-$ LoRA (15M) (Ep3) & $+.0112$ $[+.0065,+.0156]$ & $+.0094$ $[+.0053,+.0133]$ & $-.0339$ $[-.0451,-.0219]$ & $+.0831$ $[+.0616,+.1039]$\\
Token (15M) $-$ LoRA (15M) (Ep3) & $+.0018$ $[-.0012,+.0048]$ & $+.0012$ $[-.0015,+.0038]$ & $+.0181$ $[+.0110,+.0254]$ & $-.0035$ $[-.0154,+.0099]$\\
Token (6M) $-$ LoRA (6M) (Ep3) & $+.0007$ $[-.0028,+.0037]$ & $-.0001$ $[-.0031,+.0026]$ & $+.0052$ $[-.0021,+.0133]$ & $+.0112$ $[-.0016,+.0241]$\\
Token (6M) $-$ frz.\ L1--12 (Ep3) & $+.0038$ $[+.0005,+.0070]$ & $+.0044$ $[+.0015,+.0073]$ & $-.0109$ $[-.0172,-.0042]$ & $+.0044$ $[-.0086,+.0178]$\\
Token (6M) $-$ LoRA+anc (Ep4) & $+.0073$ $[+.0037,+.0108]$ & $+.0066$ $[+.0035,+.0096]$ & $+.0039$ $[-.0032,+.0113]$ & $+.0360$ $[+.0205,+.0513]$\\
Token (15M) $-$ Spatial (15M) (Ep3) & $-.0093$ $[-.0140,-.0046]$ & $-.0082$ $[-.0122,-.0041]$ & $+.0520$ $[+.0387,+.0645]$ & $-.0867$ $[-.1085,-.0642]$\\
\bottomrule\end{tabular}}

\end{table}

\FloatBarrier
\subsection{Dataset sensitivity, distortion rankings, recognition and frozen-model screening}
Table~\ref{tab:qwen-diag} gathers fine-grained distortion metrics (KADID D05 color shift and D22 quantization), four-choice KADID distortion-family accuracy (760 images), ImageNet-100 four-choice object VQA (1,000 images), and five-fold ImageNet-100 linear probes with mean cosine similarity to the frozen base model at both visual interfaces.

At the 15M budget and epoch three, Spatial relay gains 0.0831 SRCC over LoRA on CSIQ when we rank all 866 images together. To assess the influence of this dataset, we recompute the equal-weight mean over the other five external datasets. Spatial relay reaches 0.7300 and LoRA reaches 0.7332, changing their difference from $+0.0112$ to $-0.0032$. Similarly, excluding PIPAL changes the difference between Token relay and LoRA from $+0.0018$ to $-0.0015$. We compute differences before rounding. These comparisons measure sensitivity to the choice of datasets. The overall CSIQ ranking includes comparisons across distortion families, so within-family correlations alone cannot establish how much of the gap comes from compression artifacts.

The KADID diagnostics distinguish ranking image quality within a distortion type from identifying a distortion family. Token relay scores higher than Spatial relay on quantization (D22), while Spatial relay scores higher on color shift (D05). On the 160 four-choice compression questions, Token relay answers 115 correctly (71.9\%), ahead of LoRA (92) and Spatial relay (90) but below the frozen model (132). The relay designs differ in their spatial operations, LoRA targets and ranks, feature inputs and anchoring losses. These comparisons therefore do not isolate the contribution of convolution or establish that either relay detects compression block boundaries.

\begin{table}[!htbp]
\centering\footnotesize\setlength{\tabcolsep}{1.8pt}
\caption{Fine-grained distortion rankings (KADID D05 color shift and D22 quantization SRCC), four-choice KADID distortion accuracy (760 images), ImageNet-100 five-fold linear probes with mean cosine to base, and ImageNet-100 four-choice VQA (1,000 images) at epoch three.}
\label{tab:qwen-diag}
\begin{tabular*}{\linewidth}{@{\extracolsep{\fill}}l!{\color{tabledivider}\vrule width 0.35pt}rr!{\color{tabledivider}\vrule width 0.35pt}rrrrr!{\color{tabledivider}\vrule width 0.35pt}rrr@{}}\toprule
 & \multicolumn{2}{c}{KADID slices} & \multicolumn{5}{c}{KADID 4-choice distortion (\%)} & \multicolumn{3}{c}{ImageNet-100 (\%)}\\
\cmidrule(lr){2-3}\cmidrule(lr){4-8}\cmidrule(l){9-11}
Model (epoch 3) & D05 & D22 & All & Blur & Color & Comp. & Noise & Patch (cos) & Merger (cos) & VQA\\
\midrule
Base & $-.039$ & .468 & 52.6 & 53.0 & 52.0 & 82.5 & 29.0 & 84.68 (1.000) & 92.34 (1.000) & 98.9\\
\midrule[.3pt]
LoRA (6M) & .340 & .720 & 71.8 & 93.0 & 51.0 & 58.1 & 82.5 & 80.58 (.9999) & 90.22 (.8903) & 99.1\\
LoRA + anchor (6M) & .321 & .747 & 70.3 & 91.5 & 51.5 & 70.0 & 68.0 & 84.40 (1.000) & 92.20 (.9836) & 99.0\\
Token relay (frz.\ L1--12) & .266 & .643 & 67.4 & 89.5 & 52.5 & 68.8 & 59.0 & 84.94 (1.000) & 92.34 (.9880) & 98.9\\
Token relay (6M) & .392 & .665 & 69.7 & 89.5 & 53.5 & 66.2 & 69.0 & 84.26 (1.000) & 92.12 (.9752) & 98.7\\
\midrule[.3pt]
LoRA (15M) & .322 & .717 & 70.8 & 92.0 & 54.0 & 57.5 & 77.0 & 81.44 (.9999) & 91.60 (.9123) & 99.1\\
Token relay (15M) & .333 & .752 & 69.6 & 88.5 & 54.5 & 71.9 & 64.0 & 84.50 (1.000) & 92.12 (.9732) & 98.9\\
Spatial relay (15M) & .441 & .388 & 69.1 & 90.0 & 55.5 & 56.2 & 72.0 & 83.40 (.9999) & 91.36 (.9501) & 98.9\\
\bottomrule\end{tabular*}

\end{table}

\paragraph{Frozen-model screening.}
The term ``training-free'' refers to the absence of gradient updates to Qwen. In the screening experiment in Section~\ref{sec:relay}, we keep all Qwen weights frozen and use labeled KonIQ images to fit and calibrate the injection rule. We first select block~18 by cross-validation on the 7,046 training images. For this diagnostic, ridge penalties span 33 logarithmically spaced values from $10^{-2}$ to $10^6$. We then fit the readouts on 6,654 images, using a subset of 1,109 to estimate a merger direction from the frozen model's scores. On the remaining 392 labeled images we select the injection operator and gain by SRCC subject to a mean merger cosine similarity of at least 0.92 to the original features. The selected operator combines image-level and local block-18 ridge scores with equal weights and uses gain 2.0.

Screening uses $336\times336$ inputs and 144 merged tokens on a score-stratified subset of 6,369 test images (1,000 KonIQ and 5,369 external). Injection raises external mean SRCC from 0.6535 to 0.6921, compared with 0.7052 for a standalone block-18 probe on the same subset. KonIQ SRCC rises from 0.6385 to 0.8444. The learned adaptations in Table~\ref{tab:multi} use $448\times448$ inputs and the full 15,884-image evaluation.

\end{document}